\documentclass[lettersize,journal]{IEEEtran}
\usepackage{amsmath,amsfonts}
\usepackage{algorithmic}
\usepackage{algorithm}
\usepackage{array}
\usepackage{orcidlink}
\usepackage{graphicx}
\usepackage{multirow}
\usepackage{tablefootnote}
\usepackage{adjustbox}
\usepackage[caption=false,font=normalsize,labelfont=sf,textfont=sf]{subfig}
\usepackage{textcomp}
\usepackage{stfloats}
\usepackage{url}
\usepackage{verbatim}
\usepackage{cite}
\usepackage{booktabs}
\usepackage{siunitx}

\makeatletter
\def\bstctlcite{\@ifnextchar[{\@bstctlcite}{\@bstctlcite[@auxout]}}
\def\@bstctlcite[#1]#2{\@bsphack
	\@for\@citeb:=#2\do{%
		\edef\@citeb{\expandafter\@firstofone\@citeb}%
		\if@filesw\immediate\write\csname #1\endcsname{\string\citation{\@citeb}}\fi}%
	\@esphack}
\makeatother

\begin{document}
\bstctlcite{IEEEexample:BSTcontrol}

\title{Long-Tailed Land-Cover Segmentation \\in Single-Polarization SAR Imagery}

\makeatletter
\renewcommand{\IEEEauthorrefmark}[1]{%
	\raisebox{0pt}[0pt][0pt]{\textsuperscript{\footnotesize #1}}%
}
\makeatother

\author{
    \IEEEauthorblockN{
        Ali Caglayan\IEEEauthorrefmark{1}\IEEEauthorrefmark{2}\IEEEauthorrefmark{3}\orcidlink{0000-0002-3408-8659}, 
        Nevrez Imamoglu\IEEEauthorrefmark{1}\orcidlink{0000-0002-2661-599X},
        Hirokatsu Kataoka\IEEEauthorrefmark{1}\IEEEauthorrefmark{4}\orcidlink{0000-0001-8844-165X}, 
        Toru Kouyama\IEEEauthorrefmark{1}\orcidlink{0000-0002-1060-3986},
        Begum Demir\IEEEauthorrefmark{2}\IEEEauthorrefmark{3}\orcidlink{0000-0003-2175-7072}, 
    }\\
    \IEEEauthorblockA{
        \IEEEauthorrefmark{1}\textit{National Institute of Advanced Industrial Science and Technology (AIST)}, Tokyo, Japan
    }\\
    \IEEEauthorblockA{
    \IEEEauthorrefmark{2}\textit{Berlin Institute for the
    	Foundations of Learning and Data (BIFOLD)}, Berlin, Germany
    }\\
    \IEEEauthorblockA{
    \IEEEauthorrefmark{3}\textit{Technische Universit\"at Berlin}, Berlin, Germany
    }\\
    \IEEEauthorblockA{
    \IEEEauthorrefmark{4}\textit{Visual Geometry Group (VGG), University of Oxford}, Oxford, United Kingdom
    }
    \thanks{Manuscript received April 19, 2021; revised August 16, 2021.}
}

\markboth{Journal of \LaTeX\ Class Files,~Vol.~14, No.~8, August~2021}%
{Shell \MakeLowercase{\textit{et al.}}: A Sample Article Using IEEEtran.cls for IEEE Journals}


\maketitle

\begin{abstract}
    Synthetic aperture radar (SAR) imagery supports land-cover mapping where clouds limit optical observations, but rare categories may still occupy only a small number of labeled pixels even in training patches that contain them. We propose a framework for nine-class segmentation of ALOS-2/PALSAR-2 HH imagery over Japan to examine how patch selection and the training objective affect rare-category recognition. We systematically evaluate a SAR foundation model for the downstream task of long-tailed land-cover segmentation across head, medium, and tail categories. Our framework incorporates high-resolution features from an encoder pretrained with SAR-W-MixMAE into a multiscale decoder that alternates convolutional refinement with stepwise upsampling. During fine-tuning, we use class frequencies among labeled training pixels to adjust the logits in the cross-entropy term while retaining Dice loss. With training-set size and loss weights held fixed, our proposed category-aware sampling improves the mean test intersection over union (IoU) of the three tail classes by 5.81 percentage points over uniform sampling. Under the same category-aware sampling protocol, the final model consistently improves on the baseline, achieving an overall mean test IoU of 50.74\% on the Japan-wide ALOS-2 LULC benchmark. Diagnostic analyses reveal persistent class-specific confusion, poor coverage of small annotated regions, and only modest gains from threshold adjustment. Our findings highlight the importance of training-sample selection and class-prior-aware optimization for rare-category recognition, while identifying the recovery of small regions, particularly those associated with man-made structures, as a continuing challenge.
\end{abstract}


\section{Introduction}
\label{sec:intro}
\IEEEPARstart{L}{arge-scale} pretraining has become a key approach for foundation models, with masked image modeling (MIM) providing an effective way to learn transferable representations from unlabeled imagery~\cite{2023_CVPR_MixMAE,2022_CVPR_MAE}. In remote sensing, self-supervised pretraining has been widely explored for optical RGB~\cite{wang2022advancing,ayush2021geography} and multispectral imagery~\cite{hong2024spectralgpt,noman2024rethinking,2024_CVPR_S2MAE}. However, applying these approaches to synthetic aperture radar (SAR) imagery presents additional challenges because SAR relies on different imaging principles. Radar backscatter depends on surface structure, moisture, and imaging geometry~\cite{srivastava2009large}. Consequently, the same land-cover category can produce different responses, while distinct categories may exhibit similar backscatter~\cite{mahdianpari2017random}. These ambiguities make pixel-level land-cover segmentation particularly challenging.

When only a single polarization is available, spatial patterns and surrounding context become particularly important for interpreting ambiguous backscatter responses. A segmentation model must therefore capture this context while preserving sufficient local detail to delineate small or narrow features. Recent SAR-specific pretraining methods offer several ways to learn transferable representations. SARCLIP~\cite{sarclip2026} aligns SAR images with text descriptions, while SAR-JEPA~\cite{sarjepa2024} learns to predict gradient features in masked regions. SUMMIT~\cite{2025_IJAG_SUMMIT} combines MIM with auxiliary tasks for denoising and learning spatial scattering features. SARFormer~\cite{sarformer_2025_CVPR} also draws on information about how each image was acquired by encoding the look angle, azimuth angle, and imaging mode. These studies highlight the value of pretraining strategies adapted to SAR imagery.

Nevertheless, even with a pretrained SAR encoder, preserving spatial detail remains challenging in land-cover segmentation. Speckle can obscure land-cover boundaries, while spatial downsampling in the encoder may suppress small or narrow structures. In the predicted map, boundaries may therefore appear overly smooth, and narrow structures may be fragmented or missed altogether. In addition, imbalanced land-use/land-cover (LULC) class distributions can bias training toward frequent categories, while redundant satellite observations can limit the diversity of training samples. These issues can be particularly challenging for rare classes under long-tailed label distributions. In our preliminary work~\cite{caglayan_igarss2026}, we adapted an encoder pretrained with SAR-W-MixMAE~\cite{2026_JSTARS_SARWMixMAE} to nine-class LULC segmentation over Japan using single-polarization ALOS-2/PALSAR-2 HH imagery. To preserve local detail, we included the highest-resolution encoder features in the decoding pathway, drawing on earlier work on hierarchical features and fine-grained localization~\cite{Yosinski2014NIPS,hariharan2015hypercolumns}. We also introduced a progressive segmentation head that alternates convolutional refinement with upsampling. During fine-tuning, we scaled the class weights in the focal term of the Focal + Dice objective.

Rare categories can remain difficult to recognize even when class imbalance is addressed during training. Wang et al.~\cite{2022_JSTARS_AIRPolSAR} reported poor segmentation of the least represented category in AIR-PolSAR-Seg. NRSANet also performed poorly on this category despite giving greater weight to infrequent classes in its training loss~\cite{2025_JSTARS_NoiseResilient}. Loss weighting addresses only one aspect of this problem. Moreover, patches from different locations or dates can show similar landscapes. Even when a rare class is present in a patch, it may occupy only a few labeled pixels. These observations raise two related questions. How does patch selection change the model's exposure to rare categories, and how does the training objective affect its ability to distinguish their pixels?

To investigate these questions, we extend our preliminary work~\cite{caglayan_igarss2026} by comparing category-aware and uniform patch sampling and evaluating class-prior logit adjustment during fine-tuning. To the best of our knowledge, this is the first study to systematically evaluate a SAR foundation model for long-tailed land-cover semantic segmentation across head, medium, and tail categories. We define these groups by the frequency of each class among labeled training pixels. Our contributions are as follows:

\begin{itemize}
	\item We present a reproducible dataset-construction pipeline for nine-class LULC segmentation using single-polarization ALOS-2/PALSAR-2 imagery and Japan's high-resolution LULC reference map~\cite{JAXA_HRLULC_2312}. Using equally sized training sets and common validation and test sets, we examine how category-aware and uniform random sampling affect training-data composition and rare-category recognition.
	\item We systematically examine the hierarchical representations of the SAR-pretrained encoder, comparing features from the penultimate and final encoder stages, and different feature-fusion strategies to assess their contributions to semantic segmentation.
	\item We investigate long-tail-aware optimization by comparing the Focal + Dice objective in our preliminary conference work with logit-adjusted alternatives. Through controlled experiments, we examine the effects of class-prior adjustment on overall segmentation performance and minority-class recognition.
	\item We provide a comprehensive evaluation across head, medium, and tail categories, complemented by diagnostic analyses of class confusion, prediction behavior, threshold sensitivity, and spatial coverage of small annotated regions. These analyses, together with qualitative and large-area predictions, provide further insight into the remaining challenges of single-polarization SAR land-cover segmentation.
\end{itemize}

To support reproducibility, we will release the code together with the split metadata and aggregate dataset statistics.

\section{Related Work}
\label{sec:relatedwork}

\subsection{SAR Semantic Segmentation for LULC Mapping}
\label{subsec:related_sar_segmentation}

SAR imagery can be acquired day or night, even under cloud cover, making it useful for land-use and land-cover (LULC) mapping. However, speckle, geometric distortions, and overlapping backscatter responses complicate the discrimination of heterogeneous land-cover categories and the delineation of their boundaries~\cite{2021_JSTARS_WideArea,2025_JSTARS_NoiseResilient}. Earlier work illustrates the difficulty of separating closely related categories~\cite{2008_TGRS_PBand}.

Encoder--decoder models have been investigated for land-cover classification at different levels of detail. Building-focused research benchmarks segmentation architectures using 1-m GaoFen-3 imagery, emphasizing building delineation across diverse urban environments~\cite{2021_JSTARS_GaoFen}. Broader mapping studies instead evaluate multiscale networks for five CORINE-derived classes using dual-polarization Sentinel-1 mosaics~\cite{2021_JSTARS_WideArea}. Recent benchmarks extend the range of sensing conditions and semantic detail. For example, AIR-PolSAR-Seg~\cite{2022_JSTARS_AIRPolSAR} provides six terrain categories from fully polarimetric GaoFen-3 observations, while OpenEarthMap-SAR~\cite{2025_GRSM_OpenEarthMap} supports eight-class mapping with submeter SAR imagery and paired optical observations. These settings include distinct combinations of spatial detail, polarization diversity, and class definitions. Nevertheless, richer observations do not eliminate difficulties associated with uneven class representation. AIR-PolSAR-Seg reports particularly poor segmentation of its sparsely represented land-use category~\cite{2022_JSTARS_AIRPolSAR}.

Beyond adapting generic segmentation networks, recent methods explicitly address SAR image characteristics. NRSANet combines scattering-aware attention with noise-aware boundary refinement to improve feature discrimination and delineation~\cite{2025_JSTARS_NoiseResilient}. Multimodal approaches provide another route by introducing complementary optical information. ASANet uses modality-specific feature weighting and successive channel and spatial fusion to integrate RGB and SAR representations~\cite{2024_ISPRS_ASANet}. Such approaches can exploit information unavailable to a single SAR channel. In single-polarization SAR images, different land-cover classes can produce similar radar returns. Patterns across neighboring pixels can help distinguish these classes. Also, limited spatial detail makes it difficult to delineate small structures. Annotation availability presents another practical challenge. Geng et al.~\cite{2026_ISPRS_WeaklySupervised} address this through weakly supervised SAR segmentation using image-level labels, combining gradient-based activation maps from multiple network layers with inter-pixel relationship learning to generate and refine pixel-level pseudo-labels.

Our preliminary study in~\cite{imamoglu_rssj2025} investigated self-supervised pretraining and downstream LULC segmentation using single-polarization HH ALOS-2/PALSAR-2 imagery. We subsequently refined this framework through high-resolution feature injection, progressive Refine-Up decoding, and scaled focal weighting within a Focal + Dice objective in~\cite{caglayan_igarss2026}. The present work extends that framework through a systematic investigation of category-aware sampling, hierarchical feature selection, and prior-aware optimization for nine-class, long-tailed SAR segmentation, with particular attention to minority-category recognition.

\subsection{Self-Supervised Representation Learning for SAR}
\label{subsec:related_sar_representation}

Self-supervised learning offers a way to learn transferable features from unlabeled data before adapting them to supervised tasks. For dense prediction, it enables pretraining without pixel-level annotations. Masked image modeling (MIM) learns by predicting hidden image content. In MAE, He et al.~\cite{2022_CVPR_MAE} encode only visible patches and reconstruct the missing pixels with a lightweight decoder. Liu et al.~\cite{2023_CVPR_MixMAE} adapt this approach to hierarchical vision transformers by mixing visible patches from different images into a complete spatial grid and reconstructing each source image separately. The resulting hierarchy provides features at multiple resolutions for downstream segmentation decoders.

In Earth observation, the information available for predicting a missing region depends on how the scene was observed. Cong et al.~\cite{2022_NeurIPS_SatMAE} incorporate acquisition-time or spectral-band information, while Li et al.~\cite{2024_CVPR_S2MAE} represent spatial--spectral cubes as tokens. Reed et al.~\cite{2023_ICCV_ScaleMAE} account for spatial resolution through positional encoding based on ground sampling distance and reconstruction of low- and high-frequency image components. Sun et al.~\cite{2023_TGRS_RingMo} address the masking strategy in RingMo through patch-incomplete masking, retaining some pixels within selected patches during reconstruction pretraining.

Complementary information can also be obtained from different sensors. Wang et al.~\cite{2023_GRSM_SSL4EO} introduce SSL4EO-S12, a dataset of geographically and seasonally diverse Sentinel-1 and Sentinel-2 observations for multimodal pretraining. Fuller et al.~\cite{2023_NeurIPS_CROMA} combine radar--optical contrastive alignment with masked reconstruction in CROMA, supporting downstream use of radar alone, optical alone, or both. AnySat~\cite{2025_CVPR_AnySat} uses scale-adaptive encoders to process data from different sensors and learns by predicting embeddings for masked regions, while TerraMind~\cite{2025_ICCV_TerraMind} learns to generate one type of data from another, such as land-cover maps from optical imagery. These frameworks benefit complementary information shared across modalities during pretraining and support different combinations of downstream inputs.

SAR-specific studies have also examined which prediction targets yield useful representations. SAR-JEPA and SARATR-X use multiscale gradient targets designed to reduce sensitivity to speckle and retain target structure~\cite{2024_ISPRS_PredictingGradient,2025_TIP_SARATRX}. SARATR-X combines this target design with a hierarchical backbone, pretrained first on natural images and then on SAR observations. SUMMIT supplements masked reconstruction with denoising, edge, and scattering-point reconstruction tasks~\cite{2025_IJAG_SUMMIT}. These studies emphasize target-oriented applications, including classification, detection, and, for SUMMIT, instance segmentation. SARMAE combines reconstruction from noise-corrupted inputs with alignment to a frozen optical teacher and evaluates transfer to SAR semantic segmentation~\cite{2026_CVPR_SARMAE}. This evaluation is directly relevant to LULC mapping, where pretrained features must support discrimination among neighboring land-cover categories throughout a scene.

Our earlier SAR-W-MixMAE~\cite{2026_JSTARS_SARWMixMAE} adapts mixed masked pretraining by weighting reconstruction errors using linear-scale backscatter separately for each polarization, while retaining a hierarchical encoder. Its original evaluation used Sentinel-1 VV and VH observations for multilabel classification and flood detection. Here, we use this approach to pretrain a hierarchical encoder on single-polarization ALOS-2/PALSAR-2 HH observations and investigate its use for long-tailed LULC semantic segmentation, with particular attention to minority-category recognition.

\subsection{Long-Tailed Dense Prediction}
\label{subsec:related_long_tailed_dense_prediction}

In long-tailed recognition, frequent categories dominate the training distribution, while rare categories have fewer training examples, making them more difficult to learn. In semantic segmentation, this imbalance arises both across images and within them~\cite{2025_PRL_PAT}. A land-cover category may occur in several training patches yet contribute few labeled pixels if it occupies only small or fragmented regions. Sampling more patches containing that category can therefore increase its representation in training, even if other categories dominate the pixel distribution.

Different approaches address class imbalance by adjusting how training examples contribute to the learning process. Focal loss was introduced for dense object detection to reduce the influence of well-classified examples, particularly abundant background negatives~\cite{2017_ICCV_FocalLoss}. In image classification, Cui et al.~\cite{2019_CVPR_ClassBalancedLoss} instead give more weight to classes with fewer effective training samples. Class frequencies can also be used to adjust prediction scores. Ren et al.~\cite{2020_NeurIPS_BalancedMetaSoftmax} incorporate class counts into the training softmax, while Menon et al.~\cite{2021_ICLR_Longtail} use class priors to adjust logits either during training or after the classifier has been trained.

In instance segmentation, each example of a frequent object class also serves as a negative example for competing classes. Wang et al.~\cite{2021_CVPR_SeesawLoss} address this with Seesaw Loss, which reduces repeated penalties on rare classes but strengthens the penalty when an incorrect class outscores the true one. For semantic segmentation, the loss can also account for the spatial extent of each class. Sudre et al.~\cite{2017_MICCAI_GeneralisedDice} give classes with smaller annotated volumes greater weight when measuring overlap in medical images. Other methods act on individual pixel predictions. Wang et al.~\cite{2023_CVPR_BalancingLogit} perturb class scores during training, with larger variations for less frequent classes, whereas Do et al.~\cite{2025_PRL_PAT} adapt the loss at each pixel according to prediction confidence.

In our nine-class LULC segmentation of single-polarization ALOS-2/PALSAR-2 HH imagery, minority categories are often underrepresented and difficult to distinguish from other land-cover categories with similar backscatter characteristics. We therefore investigate category-aware sampling to increase exposure to minority regions and prior-aware optimization to account for unequal class frequencies in pixel-wise discrimination.

\begin{figure*}[t!]
	\centering
	\includegraphics[width = \textwidth]{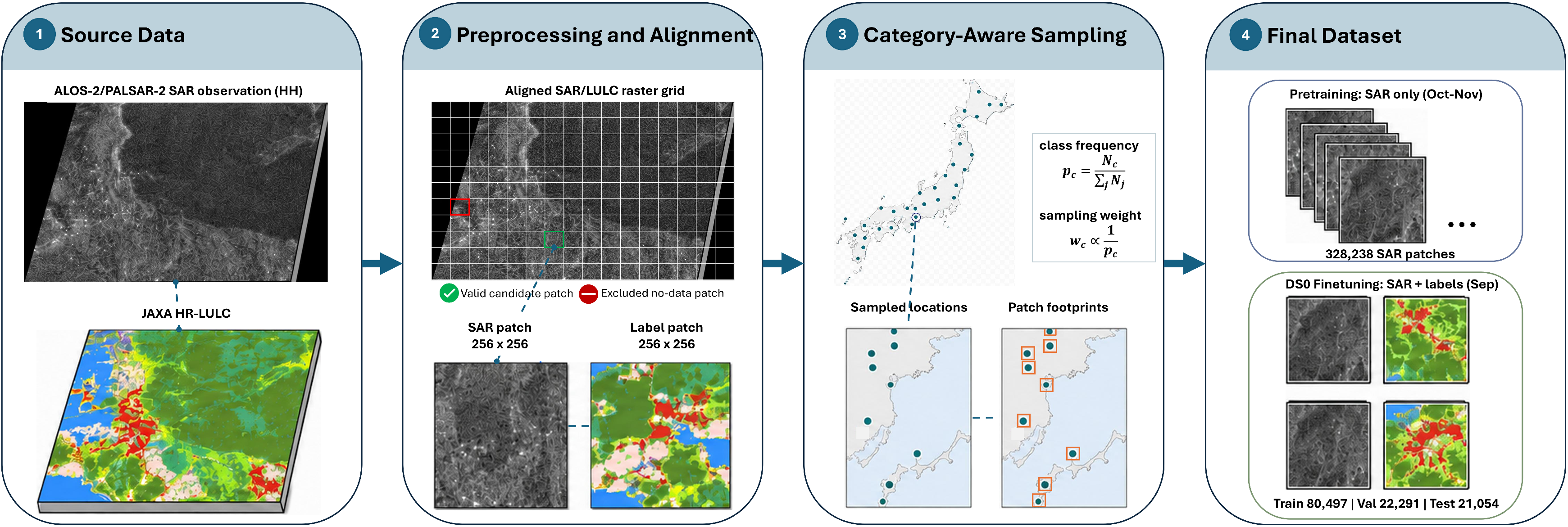}
	\centering
	\caption{Overview of the dataset construction pipeline. (1) Source ALOS-2/PALSAR-2 HH observations and JAXA HR-LULC maps. (2) Spatial alignment and division into non-overlapping \(256\times256\) patches, with no-data patches excluded and paired SAR–label patches retained. (3) Category-aware sampling based on inverse class frequency, followed by geospatial anchoring of sampled locations to patch footprints. (4) Final datasets used for SAR-only pretraining and DS0 supervised finetuning.}\label{fig:dataset_construction}
\end{figure*}

\section{Dataset Construction}
\label{dataset_construction}

\subsection{Data Preparation}

The dataset was constructed by co-registering single-polarization HH observations acquired by ALOS-2/PALSAR-2 over Japan between September and November 2022 with the JAXA High-Resolution Land-Use and Land-Cover (HR-LULC) Map of Japan, version 23.12. The HR-LULC product provides approximately 10~m land-cover information over Japan using 14 semantic categories in addition to an unclassified label \cite{JAXA_HRLULC_2312}. The overall preparation workflow comprises SAR radiometric processing, geospatial alignment with the LULC reference, patch generation, and semantic label remapping, as illustrated in Fig.~\ref{fig:dataset_construction}. The dataset-construction procedure extends the preliminary pipeline introduced in our previous studies \cite{caglayan_igarss2026, imamoglu_rssj2025} with a more comprehensive characterization of the resulting training data.

\textbf{SAR preprocessing.}
The stored GeoTIFF pixel values were first downsampled by a factor of two in each spatial direction using local-average resampling, while preserving the georeferencing information. The resampled values were then converted using the product LUT and expressed in decibels. Thus, spatial averaging was performed on the stored pixel values before calibration, rather than on calibrated backscatter power. For a Level-2.1 GeoTIFF product, the linear-domain backscatter coefficient is obtained as \cite{JAXA_PALSAR2_GEOTIFF}
\begin{equation}
	\sigma^{0}_{\mathrm{lin}}
	=
	\frac{M^{2}+B}{A},
\end{equation}
where $M$ denotes the resampled stored-pixel value, $A$ is the LUT scaling coefficient, and $B$ is the offset. The calibrated value is then expressed in the decibel domain as
\begin{equation}
	\sigma^{0}_{\mathrm{dB}}
	=
	10\log_{10}\!\left(\sigma^{0}_{\mathrm{lin}}\right).
\end{equation}
Invalid and no-data observations were retained as masks and excluded from subsequent semantic supervision and evaluation.

\textbf{Geospatial alignment.}
For each SAR observation, the overlapping HR-LULC tiles were identified from their geographic extents and mosaicked to cover the SAR footprint. The resulting categorical raster was reprojected and resampled onto the SAR grid while preserving discrete class identities, rather than interpolating the numerical class codes. The aligned label raster was then clipped to the SAR extent, and locations corresponding to invalid SAR observations or unclassified LULC pixels were assigned the ignore label $-1$. This procedure produced spatially matched SAR--label pairs with common extent, resolution, and projection.

The aligned rasters were divided into non-overlapping $256\times256$-pixel patches. Each patch retained the acquisition metadata, geographic extent, and correspondence between the SAR observation and semantic label map.

\textbf{Nine-class semantic taxonomy.}
The original 14 HR-LULC categories were consolidated into nine classes for the downstream segmentation task. Paddy field and cropland were merged into a single Cropland category, while the five forest-related categories including deciduous broad-leaved forest (DBF), deciduous needle-leaved forest (DNF), evergreen broad-leaved forest (EBF), evergreen needle-leaved forest (ENF), and bamboo forest were merged into a single Forest category. The remaining categories were preserved individually, resulting in Water, Built-up, Cropland, Grassland, Forest, Bare, Solar Panel, Wetland, and Greenhouse. The original unclassified category was excluded from supervision using the ignore label. This remapping reduces unnecessary fragmentation among closely related land-cover subclasses while retaining the categories required for the Japan-wide LULC segmentation task \cite{JAXA_HRLULC_2312,caglayan_igarss2026}.

\subsection{Category-Aware Sampling}

Uniform sampling from a national-scale satellite archive can strongly favor spatially dominant land-cover categories while repeatedly selecting geographically redundant regions. To improve the representation of less frequent categories, we therefore used the HR-LULC reference to construct category-aware geospatial sampling anchors. The semantic information was used only during dataset construction; the self-supervised pretraining procedure itself remained label-free.

Let $N_c$ denote the number of valid HR-LULC pixels belonging to category $c$, and define its empirical frequency as
\begin{equation}
	p_c
	=
	\frac{N_c}
	{\sum_{j=1}^{14} N_j}.
\end{equation}
To increase sample locations associated with infrequent categories, each class was assigned an inverse-frequency weight,
\begin{equation}
	\tilde{w}_c
	=
	\frac{1}{p_c},
	\qquad
	w_c
	=
	\frac{\tilde{w}_c}
	{\sum_{j=1}^{14}\tilde{w}_j}.
\end{equation}

One million georeferenced locations were sampled according to $w_c$. Each sampled location acts as an \textit{anchor}, defined by its geographic coordinates and reference category, and identifies the corresponding non-overlapping $256\times256$ ALOS-2 patch. Because multiple anchors may fall inside the same patch, duplicate patch footprints were retained only once. Patches containing exclusively forest labels were also removed to reduce redundancy among forest-dominated observations. Importantly, the anchor category is used only to guide spatial sampling and is not treated as a patch-level label; every retained patch remains a dense multi-class segmentation sample.

Across the September--November 2022 observations, the preprocessing pipeline produced $1{,}960{,}037$ non-overlapping candidate SAR patches. October and November observations were used for self-supervised pretraining, from which category-aware selection yielded $328{,}238$ unlabeled patches. September observations were reserved for the supervised downstream task. The resulting category-aware finetuning dataset, denoted DS0, contains $123{,}842$ aligned SAR--label pairs and is divided into 80,497 training, 22,291 validation, and 21,054 test samples. This temporal separation prevents the images used for supervised finetuning and evaluation from being reused during self-supervised pretraining.

Category-aware sampling increases the occurrence of geographically uncommon land-cover types but does not remove the underlying long-tailed distribution of dense semantic labels. Table~\ref{tab:ds0_train_priors} reports the empirical class priors computed exclusively from valid pixels in the DS0 training split. Forest alone accounts for approximately 54.06\% of the supervised pixels, whereas Solar Panel and Greenhouse account for only 0.30\% and 0.59\%, respectively. These statistics are later used to define the prior-aware training objective.

\begin{table}[t]
	\centering
	\caption{Class distribution of valid pixels in the DS0 training split. The groups are defined by ranking the nine classes according to training-pixel frequency and dividing them into three equally sized subsets.}
	\label{tab:ds0_train_priors}
	\renewcommand{\arraystretch}{1.15}
	\begin{tabular}{lcc}
		\hline
		\textbf{Class} & \textbf{Training prior $\pi_k$} & \textbf{Group} \\
		\hline
		Water       & 0.0658 & Medium \\
		Built-up    & 0.1188 & Head   \\
		Cropland    & 0.1275 & Head   \\
		Grassland   & 0.0841 & Medium \\
		Forest      & 0.5406 & Head   \\
		Bare        & 0.0228 & Tail   \\
		Solar Panel & 0.0030 & Tail   \\
		Wetland     & 0.0314 & Medium \\
		Greenhouse  & 0.0059 & Tail   \\
		\hline
	\end{tabular}
\end{table}

Accordingly, the head group consists of Built-up, Cropland, and Forest; the medium group contains Water, Grassland, and Wetland; and the tail group contains Bare, Solar Panel, and Greenhouse. This residual imbalance motivates the prior-aware loss formulation introduced in Sec.~\ref{subsec:prior_aware_objective}. For the dataset-sampling ablation, DS1 denotes a uniformly sampled training subset of 80,497 September SAR–label pairs. The official DS0 validation and test samples are excluded from the candidate pool before random selection. DS0 and DS1 therefore differ in their training subsets but share the same validation and test sets. DS0 remains the reference training dataset for the architectural and loss-function studies.
\footnote{The ALOS-2 observations used in this study are governed by the JAXA--AIST data agreement and cannot be redistributed directly. To support reproducibility, the preprocessing, alignment, sampling, split-generation, training, and evaluation code will be released together with the corresponding split metadata and aggregate dataset statistics.}

\begin{figure*}[t!]
	\centering
	\includegraphics[width = \textwidth]{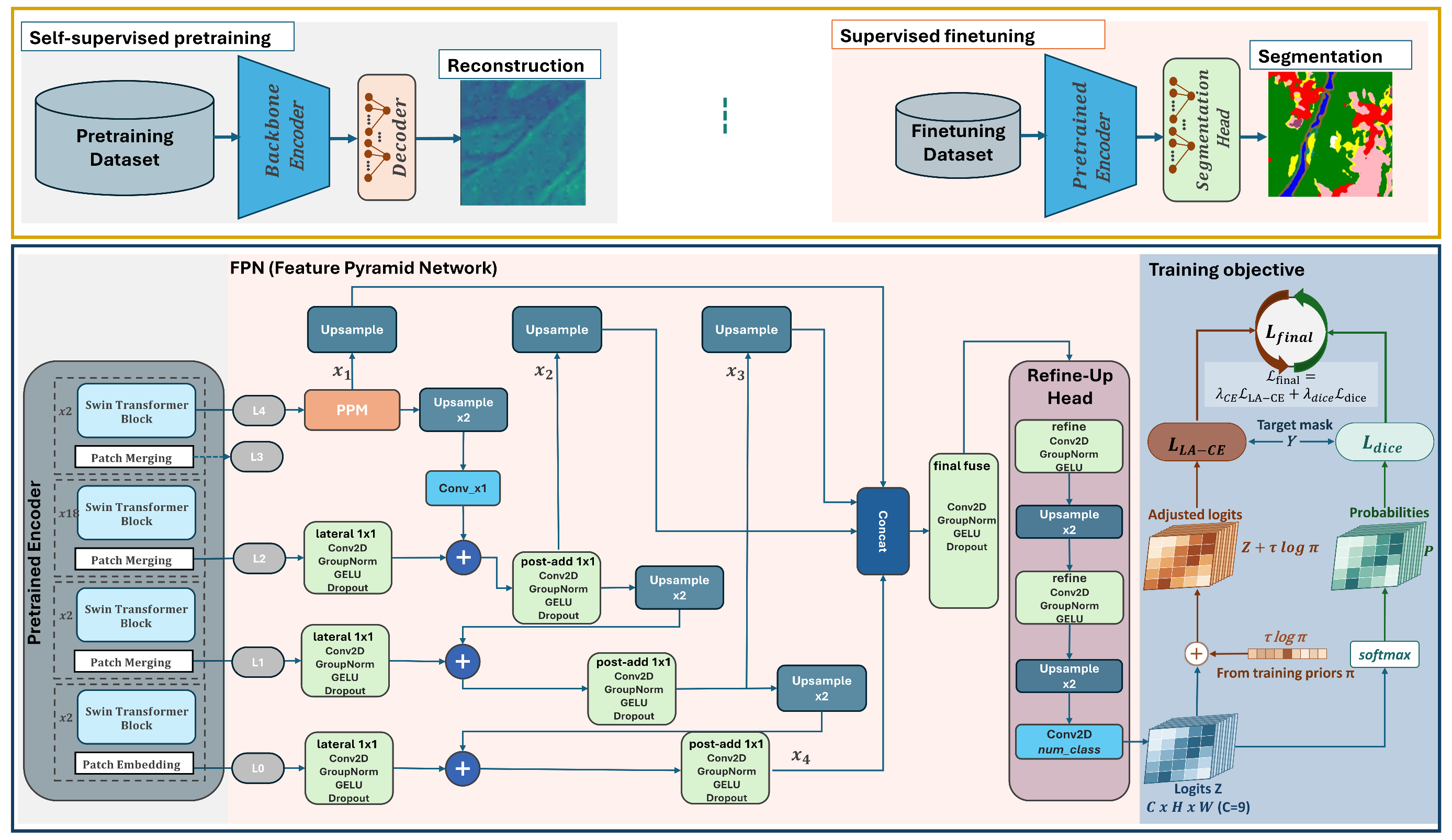}
	\centering
	\caption{Overview of the proposed SAR semantic segmentation framework. Top: Self-supervised pretraining on unlabeled ALOS-2/PALSAR-2 HH observations using SAR-W-MixMAE~\cite{2026_JSTARS_SARWMixMAE}, followed by supervised fine-tuning for nine-class LULC segmentation. Bottom: Detailed segmentation architecture comprising a pretrained hierarchical Swin encoder and a UPerNet-style decoder \cite{xiao2018unified} with a pyramid pooling module (PPM), feature pyramid network (FPN), and progressive Refine-Up head. The decoder integrates hierarchical representations $L_0$, $L_1$, $L_2$, and $L_4$, while the final training objective combines logit-adjusted cross-entropy with Dice loss using the training class priors.}\label{fig:method}
\end{figure*}

\section{SAR Semantic Segmentation Framework}
\label{sec:methodology}

\subsection{Problem Formulation and Learning Overview}
\label{subsec:problem_formulation}

Let $X \in \mathbb{R}^{1 \times H \times W}$ denote a 
single-polarization SAR patch of height $H$ and width $W$, 
and let $Y \in \{-1,0,\ldots,K-1\}^{H \times W}$ denote its 
corresponding semantic reference map. Here, $K=9$ represents 
the land-cover categories defined in Sec.~\ref{dataset_construction}, while $-1$ 
indicates pixels excluded from supervision. For a spatial 
location $u$, the target label is $y_u$, and the set of valid 
pixels is defined as 
$\Omega = \{u \mid y_u \neq -1\}$. 
The objective is to learn pixel-wise land-cover representations 
from single-channel SAR observations while accounting for 
the strongly imbalanced distribution of semantic categories.

The segmentation framework comprises a hierarchical encoder 
$E_{\theta}$ with trainable parameters $\theta$ and a 
segmentation decoder $D_{\phi}$ with parameters $\phi$. 
Given the collection of hierarchical encoder representations 
$\mathcal{F}_{\mathrm{dec}}(X)$, the decoder produces 
pixel-wise logits
$Z \in \mathbb{R}^{K \times H \times W}$:
\begin{equation}
	Z = D_{\phi}\bigl(\mathcal{F}_{\mathrm{dec}}(X)\bigr).
	\label{eq:segmentation_framework}
\end{equation}
The corresponding softmax probability $p_{u,k}$ and predicted 
semantic label $\hat{y}_u$ are
\begin{equation}
	p_{u,k}
	=
	\frac{\exp(z_{u,k})}
	{\sum_{j=0}^{K-1}\exp(z_{u,j})},
	\qquad
	\hat{y}_u
	=
	\underset{k \in \{0,\ldots,K-1\}}
	{\operatorname{argmax}}\; z_{u,k},
	\label{eq:pixelwise_prediction}
\end{equation}
where $z_{u,k}$ denotes the logit for class $k$ at pixel $u$.

The encoder is initialized through self-supervised SAR representation learning and subsequently fine-tuned jointly with the segmentation decoder. The framework retains the 
high-resolution feature pathway and progressive decoding architecture introduced in our preliminary conference study~\cite{caglayan_igarss2026}. This work incorporates a prior-aware optimization objective to address the residual class imbalance, while preserving the underlying encoder--decoder architecture.

\subsection{Pretrained Hierarchical SAR Encoder}
\label{subsec:hierarchical_encoder}

The encoder is initialized using SAR-W-MixMAE~\cite{2026_JSTARS_SARWMixMAE}, which extends the mixed masked autoencoding strategy of MixMAE~\cite{2023_CVPR_MixMAE} with SAR-specific reconstruction weighting. It constructs mixed inputs from visible regions of different images and reconstructs their corresponding unmixed targets. Then, it further incorporates pixel-wise backscatter-power weighting into the reconstruction objective to account for radiometric variations in SAR observations. In this work, self-supervised pretraining uses unlabeled ALOS-2 HH observations.

The encoder adopts a Swin-based hierarchical transformer architecture~\cite{liu2021Swin}. The base configuration consists of four transformer stages with internal channel dimensions $(128,256,512,1024)$, block depths $(2,2,18,2)$, and attention-head counts $(4,8,16,32)$. The corresponding attention-window sizes are $(16,16,16,8)$ tokens. The implemented transformer blocks employ window-based multi-head self-attention with relative positional biases, residual connections, layer normalization, and feed-forward layers.

The input SAR patch is first divided into non-overlapping $4 \times 4$ patches and projected into 128-dimensional tokens. Fixed two-dimensional sinusoidal positional 
embeddings are added to the patch embeddings. We denote the resulting representation, before the first transformer stage, by $L_0$. The hierarchical feature extraction is formulated as
\begin{equation}
	L_0 = E_{\mathrm{emb}}(X),
	\qquad
	L_s = E_s(L_{s-1}),
	\quad s=1,\ldots,4,
	\label{eq:hierarchical_features}
\end{equation}
where $E_{\mathrm{emb}}$ represents the patch embedding operation, including positional encoding, and $E_s$ denotes the $s$-th transformer stage. Each of the first three stages includes patch merging after its transformer blocks, progressively reducing the spatial resolution while increasing the feature dimensionality. The fourth stage does not perform additional spatial downsampling.




For the $256 \times 256$ input patches used in this study, $L_0$, $L_1$, and $L_2$ have 128, 256, and 512 channels at spatial resolutions of $64 \times 64$, $32 \times 32$, and $16 \times 16$, respectively. Both $L_3$ and $L_4$ have 1024 channels at $8 \times 8$ resolution. Although their dimensions are identical, $L_4$ is obtained by applying the final transformer stage to $L_3$, resulting in representations of different processing depths.

For downstream semantic segmentation, the reconstruction decoder used during self-supervised pretraining is discarded and replaced with a task-specific segmentation decoder. The pretrained encoder and newly initialized decoder are then optimized jointly using dense semantic supervision. The self-supervised reconstruction objective is not retained during fine-tuning, allowing the learned SAR representations to adapt directly to the downstream segmentation task.

\subsection{Multiscale Segmentation Decoder}
\label{subsec:segmentation_decoder}

The segmentation decoder follows a UPerNet-style architecture~\cite{xiao2018unified}, integrating pyramid pooling with a feature pyramid network (FPN)~\cite{lin2017feature}. The decoder receives four hierarchical representations:
\begin{equation}
	\mathcal{F}_{\mathrm{dec}}(X)
	=
	\bigl(L_0,L_1,L_2,F_{\mathrm{top}}\bigr),
	\qquad
	F_{\mathrm{top}} = L_4.
	\label{eq:decoder_features}
\end{equation}
This configuration retains the feature-selection strategy of the preliminary conference framework~\cite{caglayan_igarss2026}. Although $L_3$ is not provided directly to the decoder, it remains part of the encoder computation because it is required to generate $L_4$. The selected representations provide four spatial scales, ranging from one-quarter to one-thirty-second of the input resolution.

The pyramid pooling module (PPM) aggregates multiscale contextual information from the top-level representation $F_{\mathrm{top}}$. Specifically, adaptive max pooling is performed at four spatial scales, with output sizes $1 \times 1$, $2 \times 2$, $3 \times 3$, and $6 \times 6$. Each pooled feature is projected into 256 channels using a $1 \times 1$ convolution, group normalization, and GELU activation. The projected features are bilinearly upsampled to the spatial resolution of $F_{\mathrm{top}}$, concatenated with the original top-level representation, and fused through an additional projection layer.

The resulting context-enhanced representation is integrated with the remaining encoder features through an FPN-style top-down pathway. At each level, the higher-level feature is upsampled by a factor of two and combined with a lateral $1 \times 1$ projection of the corresponding encoder representation. Convolutional fusion blocks with group normalization and GELU activation refine the aggregated features. The resulting pyramid representations are resized to the spatial resolution of $L_0$, concatenated along the channel dimension, and projected into a unified feature map $F_{\mathrm{seg}} \in \mathbb{R}^{256 \times H/4 \times W/4}$.

Our explicit inclusion of $L_0$ introduces high-resolution spatial information into the decoding pathway. This design reduces reliance on the deepest encoder features for recovering fine spatial details, which is particularly relevant to the delineation of small and elongated land-cover structures in SAR imagery.

To obtain full-resolution semantic predictions, the aggregated feature map is processed by the proposed progressive Refine-Up head. Let $\mathcal{R}_1$ and $\mathcal{R}_2$ denote independent refinement blocks, each consisting of a $3 \times 3$ convolution, group normalization, and GELU activation. Let $\mathcal{U}_2$ denote bilinear upsampling by a factor of two, and let $\mathcal{C}$ represent the final $3 \times 3$ convolution mapping 256 feature channels to $K$ semantic classes. The segmentation logits are
\begin{equation}
	\begin{aligned}
		Z =
		\mathcal{C}\Bigl(
		\mathcal{U}_2\bigl(
		\mathcal{R}_2\bigl(
		\mathcal{U}_2(
		\mathcal{R}_1(F_{\mathrm{seg}})
		)
		\bigr)
		\bigr)
		\Bigr).
	\end{aligned}
	\label{eq:progressive_refinement}
\end{equation}
This procedure alternates feature refinement and spatial upsampling, progressively increasing the feature resolution from $H/4 \times W/4$ to $H/2 \times W/2$ and finally $H \times W$. The resulting logits are used for pixel-wise semantic prediction according to Eq.~\eqref{eq:pixelwise_prediction}. Alternative top-level feature selections and fusion strategies involving $L_3$ and $L_4$ are examined separately in the architectural ablation study~\ref{subsec:architecture_ablation}.

\subsection{Prior-Aware Segmentation Objective}
\label{subsec:prior_aware_objective}

The semantic categories exhibit substantial differences in their pixel frequencies, as detailed in Sec.~\ref{dataset_construction}. To account for this imbalance during supervised fine-tuning, in this work, we incorporate training-time logit adjustment into the segmentation objective.

Let $N_k$ denote the number of valid training pixels belonging to class $k$ in the training split (\textit{i.e.}, DS0). The empirical class prior is
\begin{equation}
	\pi_k
	=
	\frac{N_k}
	{\sum_{j=0}^{K-1}N_j}.
	\label{eq:class_prior}
\end{equation}
The priors are computed after the final nine-class remapping, excluding pixels marked with the ignore label, and remain fixed throughout optimization. These pixel-level priors differ from the sampling weights used during dataset construction.

In our preliminary framework,  we employ a combination of class-weighted focal loss~\cite{2017_ICCV_FocalLoss} and soft dice loss~\cite{milletari2016vnet}. The class weights are obtained using the subtraction-normalized training frequencies:
\begin{equation}
	\alpha_k
	=
	\frac{1-\pi_k}
	{\sum_{j=0}^{K-1}(1-\pi_j)}.
	\label{eq:conference_alpha}
\end{equation}
For a mini-batch containing $B$ images, let $z_{b,u,k}$, $p_{b,u,k}$, and $y_{b,u}$ denote the logit, unadjusted softmax probability, and target label for pixel $u$ in image $b$, respectively. Let $\Omega_b$ be the set of valid pixels in image $b$, and define the total number of valid mini-batch pixels as $V_{\mathcal{B}}=\sum_{b=1}^{B}|\Omega_b|$. The weighted focal term is
\begin{equation}
	\begin{aligned}
		\mathcal{L}_{\mathrm{focal}}
		=
		-\frac{1}{V_{\mathcal{B}}}
		\sum_{b=1}^{B}
		\sum_{u \in \Omega_b}
		&\alpha_{\mathrm{scale}}
		\alpha_{y_{b,u}} \\
		&\cdot
		\left(1-p_{b,u,y_{b,u}}\right)^{\gamma}
		\log p_{b,u,y_{b,u}},
	\end{aligned}
	\label{eq:conference_focal}
\end{equation}
where $\gamma$ is the focusing parameter and $\alpha_{\mathrm{scale}}$ globally scales the class weights without changing their relative proportions. 

\begin{equation}
	\mathcal{L}_{\mathrm{conf}}
	=
	\lambda_{\mathrm{focal}}\,\mathcal{L}_{\mathrm{focal}}
	+
	\lambda_{\mathrm{dice}}\,\mathcal{L}_{\mathrm{dice}}.
	\label{eq:conference_objective}
\end{equation}
Our preliminary conference study uses $\alpha_{\mathrm{scale}}=2.25$, $\gamma=1.1$, $\lambda_{\mathrm{focal}}=0.57$, and $\lambda_{\mathrm{dice}}=0.32$. This objective is retained as the reference configuration for the experiments in this work.
\\

\noindent\textit{\textbf{Training-time logit adjustment:}}
In this work, we replace the focal term with logit-adjusted cross-entropy, following the prior-dependent adjustment introduced in~\cite{2021_ICLR_Longtail}. For each valid pixel, the class logits are modified as
\begin{equation}
	\widetilde{z}_{b,u,k}
	=
	z_{b,u,k}
	+
	\tau \log \pi_k,
	\label{eq:logit_adjustment}
\end{equation}
where $\tau \geq 0$ controls the adjustment strength. The adjusted logits are used exclusively in the cross-entropy branch:
\begin{equation}
	\begin{aligned}
		\mathcal{L}_{\mathrm{LA\text{-}CE}}
		=
		-\frac{1}{V_{\mathcal{B}}}
		\sum_{b=1}^{B}
		\sum_{u \in \Omega_b}
		\log
		\frac{
			\exp\left(
			\widetilde{z}_{b,u,y_{b,u}}
			\right)
		}{
			\sum_{k=0}^{K-1}
			\exp\left(\widetilde{z}_{b,u,k}\right)
		}.
	\end{aligned}
	\label{eq:la_ce}
\end{equation}
The adjustment introduces a class-dependent relative-margin requirement. For a target class $y$ and a competing class $j$, the adjusted target logit exceeds the competing logit when
\begin{equation}
	z_y-z_j
	>
	\tau\log\left(\frac{\pi_j}{\pi_y}\right),
	\label{eq:la_margin}
\end{equation}
where the pixel and image indices are omitted for clarity. When the target class is less frequent than the competing class, the right-hand side is positive. Minimizing the adjusted cross-entropy therefore encourages larger unadjusted logit margins for infrequent target categories against frequent competitors. This represents an optimization pressure rather than an explicitly enforced hard-margin constraint.

Unlike image-level long-tailed classification, the adjustment is applied densely using empirical training-pixel priors. This allows the optimization to account for the semantic distribution of valid pixels within the segmentation dataset.

The dice component remains unchanged from our previous implementation in \cite{caglayan_igarss2026}. For each image $b$ and class $k$, define the binary target indicator
$g_{b,u,k}=\mathbb{I}[y_{b,u}=k]$, where $\mathbb{I}[\cdot]$ denotes the indicator function. 
The soft dice loss is calculated independently for each image and semantic class, followed by averaging across both dimensions:
\begin{equation}
	\begin{aligned}
		\mathcal{L}_{\mathrm{dice}}
		=
		1-\frac{1}{BK}
		\sum_{b=1}^{B}
		\sum_{k=0}^{K-1}
		\frac{
			2\sum_{u\in\Omega_b}
			p_{b,u,k}g_{b,u,k}+s
		}{
			\sum_{u\in\Omega_b}p_{b,u,k}
			+
			\sum_{u\in\Omega_b}g_{b,u,k}
			+s
		},
	\end{aligned}
	\label{eq:dice_loss}
\end{equation}
where $s=1$ is the smoothing constant. Importantly, $p_{b,u,k}$ is obtained from the original model logits rather than the logit-adjusted values. No explicit class-prior weights are applied to the dice term. The class-averaged formulation provides overlap-based supervision without weighting each class in proportion to its pixel frequency.

Our final objective in this work combines logit-adjusted cross-entropy with the unadjusted dice loss:
\begin{equation}
	\mathcal{L}_{\mathrm{final}}
	=
	\lambda_{\mathrm{CE}}\,\mathcal{L}_{\mathrm{LA\text{-}CE}}
	+
	\lambda_{\mathrm{dice}}\,\mathcal{L}_{\mathrm{dice}}.
	\label{eq:journal_objective}
\end{equation}
where $\lambda_{\mathrm{CE}}=0.57$, $\lambda_{\mathrm{dice}}=0.32$, and the adopted logit-adjustment strength is $\tau=0.25$. The mixture coefficients are retained from our previous work \cite{caglayan_igarss2026}, while focal modulation and its explicit class weights are removed.

The encoder and segmentation decoder are jointly optimized using Eq~\eqref{eq:journal_objective}. The logit-adjusted cross-entropy introduces frequency-dependent discrimination pressure, while the dice component supervises semantic overlap using the original model probabilities. During inference, the adjustment is disabled, and pixel-wise predictions are obtained directly from the unadjusted logits according to Eq~\eqref{eq:pixelwise_prediction}. Alternative adjustment strengths, loss formulations, and inference-time corrections are examined separately in the experimental ablation study.

\section{Experimental Evaluation}
\label{sec:experiments}

\subsection{Experimental Setup}
\label{exp_setup}
We evaluate the proposed framework on the nine-class ALOS-2/PALSAR-2 HH semantic segmentation dataset described in Sec.~\ref{dataset_construction}, following the experimental protocol established in our preliminary conference study~\cite{caglayan_igarss2026}. The official category-aware dataset (DS0) comprises 80,497 training, 22,291 validation, and 21,054 test SAR–label pairs. The dataset partitions are kept identical across the previous works~\cite{imamoglu_rssj2025, caglayan_igarss2026} and this work, enabling direct performance comparisons. All SAR inputs are single-channel ($256\times256$) patches, normalized using the training-set mean and standard deviation. Pixels assigned the ignore label (-1) are excluded from supervision and evaluation.

The hierarchical encoder is initialized using SAR-W-MixMAE~\cite{2026_JSTARS_SARWMixMAE} self-supervised pretraining on unlabeled ALOS-2 observations. Following the previous work, pretraining is performed for 600 epochs using AdamW with a weight decay of 0.05. The base learning rate is ($1.5\times10^{-4}$), scaled linearly with the global batch size relative to 256, with 40 warm-up epochs and a cyclic learning-rate schedule decaying to zero. Pretraining is using PyTorch DistributedDataParallel with NCCL across eight NVIDIA H200 GPUs, with a global batch size of 2048.

For downstream segmentation, the pretrained encoder and task-specific decoder are jointly fine-tuned using AdamW with a weight decay of 0.05. The reference fine-tuning protocol uses a base learning rate of ($6\times10^{-4}$), an effective learning rate of ($1.2\times10^{-3}$) for a global batch size of 512, layer-wise learning-rate decay of 0.7, a minimum learning rate of ($10^{-6}$), and 10 warm-up epochs. Fine-tuning is performed for 200 epochs on the same eight-GPU infrastructure, with a batch size of 64 per GPU. Models trained without self-supervised initialization are optimized for 400 epochs. Model checkpoints are selected according to validation mIoU, and final performance is assessed on the held-out test partition.

The comparative evaluation includes four configurations: training without self-supervised pretraining, the RSSJ'25 work~\cite{imamoglu_rssj2025}, the IGARSS'26 work~\cite{caglayan_igarss2026}, and the proposed work here. The ablation studies further investigate dataset sampling, hierarchical feature selection, and segmentation objectives. For the sampling ablation, a uniformly sampled training subset (DS1) is constructed with the same number of training patches as DS0. All patches belonging to the official DS0 validation and test partitions are excluded from the DS1 training candidate pool before random selection. Both sampling strategies are evaluated using the common DS0 validation and test sets. The sampling experiments use the original DS0-derived focal-loss weights ($W_0$) as the controlled reference, with an additional configuration employing weights recalculated from DS1 ($W_1$). Architectural and loss-function ablations retain the official DS0 dataset, with their respective configurations detailed in Sec.~\ref{sec:ablations}.

Segmentation performance is primarily measured using class-wise intersection over union (IoU) and mean IoU (mIoU). For semantic class (k), IoU and class accuracy are defined as

\begin{equation}
\mathrm{IoU}_k =
\frac{\mathrm{TP}_k}
{\mathrm{TP}_k+\mathrm{FP}_k+\mathrm{FN}_k},
\qquad
\mathrm{Acc}_k =
\frac{\mathrm{TP}_k}
{\mathrm{TP}_k+\mathrm{FN}_k},
\end{equation}

where ($\mathrm{TP}_k$), ($\mathrm{FP}_k$), and ($\mathrm{FN}_k$) denote true-positive, false-positive, and false-negative pixel counts, respectively. The aggregate metrics mIoU and mean class accuracy (mAcc) are obtained by averaging the corresponding class-wise values over all nine semantic categories. To examine performance under class imbalance, we also analyze the head, medium, and tail categories using the class-frequency grouping established in Sec.~\ref{dataset_construction}.

\subsection{Comparative Performance Evaluation}
\label{subsec:comparative_eval}
\begin{table*}[t]
\centering
\caption{Progressive framework configurations evaluated on the common validation set (\%).}
\label{tab:progressive_refinement}
\small
\setlength{\tabcolsep}{5pt}
\begin{tabular}{@{}lccccc lrr@{}}
\toprule
Configuration & Pretraining & High-res. & Refine-Up & $\alpha$-scaling & Train-time LA & Training objective & mIoU & mAcc \\
\midrule
Base (pretrained) \cite{imamoglu_rssj2025} & Yes & No & No & No & No & Focal + Dice & 47.45 & 58.34 \\
+ High-res. & Yes & Yes & No & No & No & Focal + Dice & 48.99 & 59.92 \\
+ Refine-Up & Yes & Yes & Yes & No & No & Focal + Dice & 49.67 & 60.93 \\
No pretraining & No & Yes & Yes & Yes & No & Focal + Dice & 41.18 & 50.00 \\
\midrule
IGARSS'26 \cite{caglayan_igarss2026} & Yes & Yes & Yes & Yes & No & Focal + Dice & 50.26 & 61.12 \\
\textbf{This work} & Yes & Yes & Yes & No & Yes & LA-CE + Dice & \textbf{51.08} & \textbf{62.05} \\
\bottomrule
\end{tabular}

\parbox{\textwidth}{\footnotesize
\vspace{2pt}
High-res. denotes the high-resolution encoder feature supplied to the decoder.
$\alpha$-scaling denotes the additional scaling of focal-loss class weights,
not the presence or absence of class weights. Train-time LA denotes the logit
adjustment used only in the CE term. The configuration in this work uses LA-CE + Dice
($\tau=0.25$) instead of Focal + Dice. The no-pretraining run was trained for
400 epochs (other configurations: 200 fine-tuning epochs).}
\end{table*}

\begin{table*}[t]
	\centering
	\caption{Class-wise intersection over union (IoU) and mIoU on the common test set (\%).}
	\label{tab:class_iou_test}
	\small
	\setlength{\tabcolsep}{4.5pt}
	\begin{tabular}{@{}l*{10}{S[table-format=2.2]}@{}}
		\toprule
		Method & \multicolumn{3}{c}{Tail} & \multicolumn{3}{c}{Medium} & \multicolumn{3}{c}{Head} & mIoU \\
		\cmidrule(lr){2-4}\cmidrule(lr){5-7}\cmidrule(lr){8-10}
		& \shortstack{Solar Panel} & \shortstack{Greenhouse} & \shortstack{Bare} & \shortstack{Wetland} & \shortstack{Water} & \shortstack{Grassland} & \shortstack{Built-up} & \shortstack{Cropland} & \shortstack{Forest} &  \\
		\midrule
		No pretraining & 2.82 & 7.67 & 19.36 & 13.18 & 88.93 & 29.00 & 66.74 & 55.87 & 84.65 & 40.91 \\
		RSSJ'25 \cite{imamoglu_rssj2025} & 20.80 & 11.22 & 31.59 & 17.81 & 92.19 & 36.53 & 66.46 & 61.70 & 86.90 & 47.25 \\
		IGARSS'26 \cite{caglayan_igarss2026} & 23.01 & 17.14 & 32.79 & 21.65 & 93.14 & 38.18 & 69.97 & 65.28 & 88.16 & 49.93 \\
		\textbf{This work} & \textbf{24.06} & \textbf{17.99} & \textbf{34.09} & \textbf{22.65} & \textbf{93.26} & \textbf{39.34} & \textbf{70.46} & \textbf{66.18} & \textbf{88.66} & \textbf{50.74} \\
		\bottomrule
	\end{tabular}
\end{table*}

\begin{table*}[t]
\centering
\caption{Class-wise accuracy and mean class accuracy (mAcc) on the common test set (\%).}
\label{tab:class_accuracy_test}
\small
\setlength{\tabcolsep}{4.5pt}
\begin{tabular}{@{}l*{10}{S[table-format=2.2]}@{}}
\toprule
Method & \multicolumn{3}{c}{Tail} & \multicolumn{3}{c}{Medium} & \multicolumn{3}{c}{Head} & mAcc \\
\cmidrule(lr){2-4}\cmidrule(lr){5-7}\cmidrule(lr){8-10}
 & \shortstack{Solar Panel} & \shortstack{Greenhouse} & \shortstack{Bare} & \shortstack{Wetland} & \shortstack{Water} & \shortstack{Grassland} & \shortstack{Built-up} & \shortstack{Cropland} & \shortstack{Forest} &  \\
\midrule
No pretraining & 3.02 & 9.34 & 28.72 & 18.63 & 94.60 & 41.71 & 83.34 & 74.39 & 93.08 & 49.65 \\
RSSJ'25 \cite{imamoglu_rssj2025} & 27.72 & 18.38 & 44.53 & 29.92 & 96.06 & 52.56 & 82.60 & 78.75 & 92.08 & 58.07 \\
IGARSS'26 \cite{caglayan_igarss2026} & 31.72 & 24.36 & 46.44 & 32.91 & 96.85 & \textbf{53.62} & 85.56 & 81.13 & 93.56 & 60.68 \\
\textbf{This work} & \textbf{35.99} & \textbf{25.54} & \textbf{47.64} & \textbf{33.40} & \textbf{97.04} & 52.79 & \textbf{86.33} & \textbf{81.78} & \textbf{94.32} & \textbf{61.65} \\
\bottomrule
\end{tabular}
\end{table*}

\subsubsection{Progressive Refinement Analysis}

Table~\ref{tab:progressive_refinement} summarizes the progression from our previous work~\cite{imamoglu_rssj2025} to the proposed configuration, using the common validation set. Starting from the SAR-pretrained baseline, incorporating high-resolution encoder features improves mIoU from 47.45\% to 48.99\% and mAcc from 58.34\% to 59.92\%. Introducing the progressive Refine-Up decoder further increases these results to 49.67\% and 60.93\%, respectively. Applying the $\alpha$-scaling strategy within the weighted Focal + Dice objective yields the final configuration in \cite{caglayan_igarss2026}, achieving 50.26\% mIoU and 61.12\% mAcc. In contrast, the same architectural refinements without self-supervised pretraining achieve 41.18\% mIoU, despite a longer training schedule of 400 epochs. These results establish the effectiveness of the pretrained representation and the proposed successive decoder refinements.

In this work, we retain the pretrained encoder, high-resolution feature integration, and Refine-Up decoder in our previous preliminary work~\cite{caglayan_igarss2026} while adopting the prior-aware LA-CE + Dice objective with $\tau=0.25$. This configuration achieves 51.08\% mIoU and 62.05\% mAcc, corresponding to improvements of 0.82 and 0.93 percentage points over the previous work~\cite{caglayan_igarss2026}, respectively. Importantly, this refinement replaces the original weighted focal component with logit-adjusted cross-entropy rather than introducing logit adjustment into an otherwise unchanged Focal + Dice objective. Therefore, the observed improvement represents the effect of the revised training objective as a whole. The contributions of its individual components are examined separately in Sec.~\ref{subsec:loss_ablation}.

\subsubsection{Class-Wise Performance Comparison}

Tables~\ref{tab:class_iou_test} and~\ref{tab:class_accuracy_test} compare the four reference methods on the common test set using class-wise IoU and accuracy, respectively. As shown in Table~\ref{tab:class_iou_test}, mIoU increases from 40.91\% without pretraining to 47.25\% for the previous base model in \cite{imamoglu_rssj2025} and 49.93\% for \cite{caglayan_igarss2026}. This paper further improves mIoU to 50.74\%, exceeding \cite{imamoglu_rssj2025} and \cite{caglayan_igarss2026} by 3.49 and 0.81 percentage points, respectively. A similar progression is observed for mAcc, which increases from 49.65\% without pretraining to 58.07\%, 60.68\%, and 61.65\% for \cite{imamoglu_rssj2025}, \cite{caglayan_igarss2026}, and the proposed method, respectively.

Compared with \cite{caglayan_igarss2026}, the proposed method improves IoU across all nine semantic categories. The gains are particularly relevant for the tail classes. Solar Panel IoU increases from 23.01\% to 24.06\%, Greenhouse from 17.14\% to 17.99\%, and Bare from 32.79\% to 34.09\%. Consequently, the average IoU of the three tail classes increases from 24.31\% to 25.38\%, a gain of 1.07 percentage points. The corresponding improvements for the medium and head groups are 0.76 and 0.63 percentage points, respectively. Thus, although performance increases across all frequency groups, the largest average improvement occurs among the least frequent categories.

The class-wise accuracy results provide complementary evidence. In particular, Solar Panel accuracy increases from 31.72\% to 35.99\%, representing the largest improvement among the nine classes at 4.27 percentage points. Bare and Greenhouse accuracy also improve by 1.20 and 1.18 percentage points, respectively. Nevertheless, these gains are not uniform across all metrics. Grassland accuracy decreases slightly from 53.62\% to 52.79\%, despite its IoU increasing from 38.18\% to 39.34\%. This difference highlights the importance of evaluating both class-wise recognition and segmentation overlap, since improvements in IoU do not necessarily correspond to higher class-wise accuracy.

Despite the overall improvements, substantial differences remain between semantic categories. The proposed framework achieves 88.66\% IoU for Forest and 93.26\% for Water, whereas Solar Panel, Greenhouse, and Wetland remain at 24.06\%, 17.99\%, and 22.65\%, respectively. These results demonstrate that the revised framework improves minority-class segmentation without eliminating the pronounced disparities in class-wise performance. The subsequent ablation studies investigate the effects of dataset sampling, hierarchical feature selection, and prior-aware optimization, while Sec.~\ref{subsec:long_tail_diagnostics} examines the remaining class-specific limitations in greater detail.

\subsection{Ablation Studies}
\label{sec:ablations}
\subsubsection{Dataset Sampling Ablation}
\label{subsec:dataset_sampling_ablation}
We examine the effects of training-sample selection and class-weight recalculation separately using our conference architecture~\cite{caglayan_igarss2026} and the $\alpha$-scaled Focal + Dice objective. To distinguish the datasets from the experimental configurations, we use DS0 and DS1 to denote the category-aware and random-sampled training subsets defined in Sec.~\ref{dataset_construction}, respectively, and DA0--DA2 to identify the three dataset-ablation configurations. Specifically, DA0 uses DS0 with its corresponding class-weight vector $W_0$, whereas DA1 uses DS1 with the same $W_0$. DA2 retains DS1 but employs $W_1$, recalculated from the DS1 training-pixel distribution. Both training subsets contain 80,497 patches and exclude the common DS0 validation and test samples; all runs follow the protocol in Sec.~\ref{exp_setup}. Thus, DA0 versus DA1 compares sampling strategies at fixed loss weights, while DA1 versus DA2 evaluates weight recalculation on identical training data.

\begin{figure}[t]
\centering
\includegraphics[width=\columnwidth]{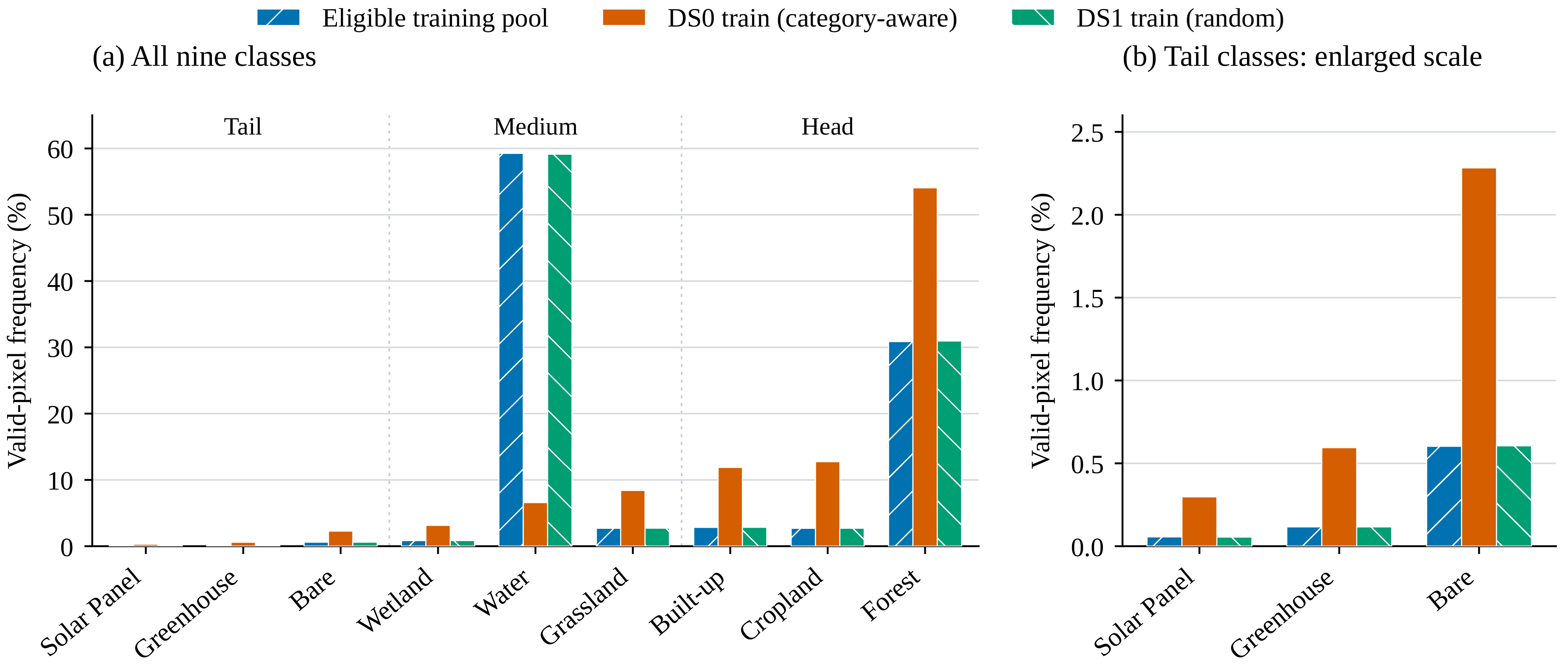}
\caption{Training-data composition after the final nine-class remapping: (a) all semantic classes, ordered by the established Tail--Medium--Head grouping; (b) the same tail-class frequencies on an enlarged vertical scale. Bars denote percentages of valid labeled pixels, not patch frequencies, and each distribution is normalized independently. The eligible training pool comprises 452,514 September SAR--label pairs after excluding the common DS0 validation and test sets. DS0 and DS1 each contain 80,497 training patches; their validation and test pixels are not included in the plotted training distributions. Group membership is fixed from DS0 training frequencies.}
\label{fig:sampling_distribution}
\end{figure}

Fig.~\ref{fig:sampling_distribution} compares valid-pixel frequencies in the eligible training pool and the two training subsets. DS1 closely follows the eligible pool, with Water accounting for 59.14\% and 59.26\% of valid pixels, respectively. The category-aware protocol in Sec.~\ref{dataset_construction} reduces the Water fraction to 6.58\% and increases the combined fraction of the three tail classes from 0.78\% in DS1 to 3.17\% in DS0, an over 4-fold enrichment. Nevertheless, Forest still accounts for 54.06\% of DS0 pixels: the protocol increases minority-class representation without producing a balanced pixel distribution.

Table~\ref{tab:sampling_ablation} shows that, with $W_0$ fixed, DA0 exceeds DA1 by 3.29 percentage points in test mIoU and 4.12 points in mAcc. The corresponding tail-group IoU increases from 18.50\% to 24.31\%, a gain of 5.81 points, compared with 2.23 and 1.80 points for the medium and head groups, respectively. Solar Panel exhibits the largest class-wise IoU difference, increasing from 14.18\% to 23.01\%. These results establish a segmentation benefit for the category-aware training subset on the common benchmark, with the largest group-level gain occurring among tail classes.

Recalculating the weights produces only a small change: DA2 improves test mIoU over DA1 by 0.08 percentage points and tail-group IoU by 0.06 points, while mAcc decreases by 0.34 points. Accordingly, adapting the subtraction-normalized class weights to DS1 does not recover the performance of category-aware selection under the evaluated conditions. These results demonstrate the advantage of category-aware sampling over uniform random sampling.

\begin{table*}[t]
\centering
\caption{Dataset sampling ablation on the common DS0 evaluation sets (\%). All runs use the conference architecture~\cite{caglayan_igarss2026} and $\alpha$-scaled Focal + Dice objective.}
\label{tab:sampling_ablation}
\small
\setlength{\tabcolsep}{6pt}
\renewcommand{\arraystretch}{1.1}
\begin{tabular}{@{}llc*{3}{S[table-format=2.2]}ccc@{}}
\toprule
Experiment & Training subset & Weights & \multicolumn{1}{c}{Validation} & \multicolumn{5}{c}{Test} \\
\cmidrule(lr){4-4}\cmidrule(lr){5-9}
 & & & mIoU & mIoU & mAcc & Tail IoU & Medium IoU & Head IoU \\
\midrule
DA0 & Category-aware (DS0) & $W_0$ & \textbf{50.26} & \textbf{49.93} & \textbf{60.68} & \textbf{24.31} & \textbf{50.99} & \textbf{74.47} \\
DA1 & Uniform random (DS1) & $W_0$ & 47.07 & 46.64 & 56.56 & 18.50 & 48.76 & 72.67 \\
DA2 & Uniform random (DS1) & $W_1$ & 47.11 & 46.72 & 56.22 & 18.56 & 48.68 & 72.91 \\
\bottomrule
\end{tabular}
\parbox{\textwidth}{\footnotesize
\vspace{3pt}
$W_0$ and $W_1$ are derived from DS0 and DS1 training pixels, respectively. Tail, Medium, and Head IoUs are unweighted means over the corresponding three classes, with group membership fixed by the DS0 training distribution. Bold indicates the highest value in each metric column.}
\end{table*}

\begin{table*}[t]
	\centering
	\caption{Ablation of the top-level decoder feature on the common DS0 validation and test sets (\%). The first three decoder inputs $L_0,L_1,L_2$ and the conference work \cite{caglayan_igarss2026} objective are retained in all variants.}
	\label{tab:architecture_ablation}
	\small
	\setlength{\tabcolsep}{6pt}
	\renewcommand{\arraystretch}{1.2}
	\resizebox{\textwidth}{!}{%
		\begin{tabular}{@{}lllcccc@{}}
			\toprule
			ID & Top-feature design & $F_{\mathrm{top}}$ & Trainable params (M)
			& \multicolumn{1}{c}{Validation}
			& \multicolumn{2}{c}{Test} \\
			\cmidrule(lr){5-5}
			\cmidrule(lr){6-7}
			& & & & mIoU & mIoU & mAcc \\
			\midrule
			A0 & Final-stage reference & $L_4$ & 90.53 & \textbf{50.26} & \textbf{49.93} & \textbf{60.68} \\
			A1 & Penultimate replacement & $L_3$ & 65.32 & 49.98 & 49.62 & 60.39 \\
			A2 & Fixed averaging & $(L_3+L_4)/2$ & 90.53 & 50.08 & 49.76 & 60.64 \\
			A3 & Concatenation + projection & $\mathrm{Conv}_{1\times1}([L_3,L_4])$ & 92.63 & 50.02 & 49.61 & 60.40 \\
			A4 & Learned scalar gate & $gL_4+(1-g)L_3$ & 90.53 & 50.11 & 49.70 & 60.58 \\
			A5 & Learned residual weighting & $(L_3+L_4)/2+\alpha_3L_3+\alpha_4L_4$ & 90.53 & 50.07 & 49.73 & 60.61 \\
			\bottomrule
		\end{tabular}
	}
	\parbox{\textwidth}{\footnotesize
		\vspace{3pt}
		Parameter counts are the trainable-parameter counts printed by the training code (rounded to 0.01 million). The A1 run excludes/freezes the unused final stage; A3 adds approximately 2.10 million parameters. In A4, $g=\sigma(\beta)$ is learned; in A5, $\alpha_3$ and $\alpha_4$ are learned independently. Bold denotes the best reported value in each metric column.}
\end{table*}

\subsubsection{Architectural Ablation}
\label{subsec:architecture_ablation}

We examine whether the penultimate representation $L_3$ can replace or complement the final representation $L_4$ at the top of the multiscale decoder. As described in Sec.~\ref{subsec:hierarchical_encoder}, both representations have 1024 channels and an $8\times8$ spatial resolution, but $L_4$ is obtained by applying the final transformer stage to $L_3$. Our preliminary work in~\cite{caglayan_igarss2026} (A0) supplies $(L_0,L_1,L_2,L_4)$ to the decoder. We also evaluated alternatives replace $L_4$ with $L_3$ (A1) or construct the top feature by fixed averaging (A2), concatenation followed by a $1\times1$ projection (A3), learned scalar gating (A4), or residual weighting around the fixed average (A5). In all cases, the earlier features ($L_0,L_1,L_2$), decoder, SAR-pretrained initialization, DS0 training, validation, and test splits, and conference $\alpha$-scaled Focal + Dice objective are retained. 

Table~\ref{tab:architecture_ablation} shows that none of the alternatives exceeds the $L_4$-only reference, which achieves 50.26\% validation mIoU and 49.93\% test mIoU. Replacing $L_4$ with $L_3$ produces 49.62\% test mIoU, although A1 also freezes the unused final encoder stage and thus changes the number of trainable parameters. Fixed averaging (A2) is the strongest alternative on the test set at 49.76\% mIoU, only 0.17 percentage points below A0. The scalar gate (A4) has the highest validation mIoU among the alternatives (50.11\%), but does not improve test performance relative to the reference. In contrast, the concatenation projection (A3) introduces approximately 2.10 million parameters without improving either metric.

The best-checkpoint A4 gate assigns weights of 0.459 and 0.541 to $L_3$ and $L_4$, respectively. A5 also yields slightly larger effective coefficients for $L_4$ (0.560) than for $L_3$ (0.544), although these coefficients are not normalized to sum to one. These values indicate a modest learned preference for the final representation within the corresponding fusion formulations, but do not establish that the two feature maps are redundant. No fusion configuration shows a consistent gain for the tail classes at the available per-class reporting precision. Thus, the evaluated alternatives provide no empirical reason to replace our top-feature design in~\cite{caglayan_igarss2026}, and this work retains $L_4$ as its deepest decoder input.

\subsubsection{Loss-Function Ablation}
\label{subsec:loss_ablation}

We distinguish the effects of replacing our conference objective \cite{caglayan_igarss2026} and introducing prior correction using the common DS0 splits,
A0 architecture, and SAR-W-MixMAE initialization. Alongside $\alpha$-scaled Focal + Dice, we evaluate LA-CE + Dice and LA-Focal + Dice, retaining the classification-term and Dice coefficients of 0.57 and 0.32, respectively. The latter uses $\gamma=1.1$ without explicit focal class weights. As described in Sec.~\ref{subsec:prior_aware_objective}, logit adjustment uses fixed class priors computed from valid DS0 training pixels and is applied only to the CE or focal loss term, depending on the configuration; Dice loss and inference use the original, unadjusted logits. An additional $\tau=0$ CE + Dice control separates prior correction from the change in loss family.

Table~\ref{tab:loss_ablation} shows that adjusted CE + Dice with $\tau=0.25$ increases validation mIoU from 50.62\% to 51.08\% and test mIoU from 50.23\% to 50.74\%, with test mAcc rising by 2.37 points. Unlike the comparison with Focal + Dice, this control changes only the prior adjustment within the CE + Dice objective.

\begin{figure}[t]
\centering
\includegraphics[width=\columnwidth]{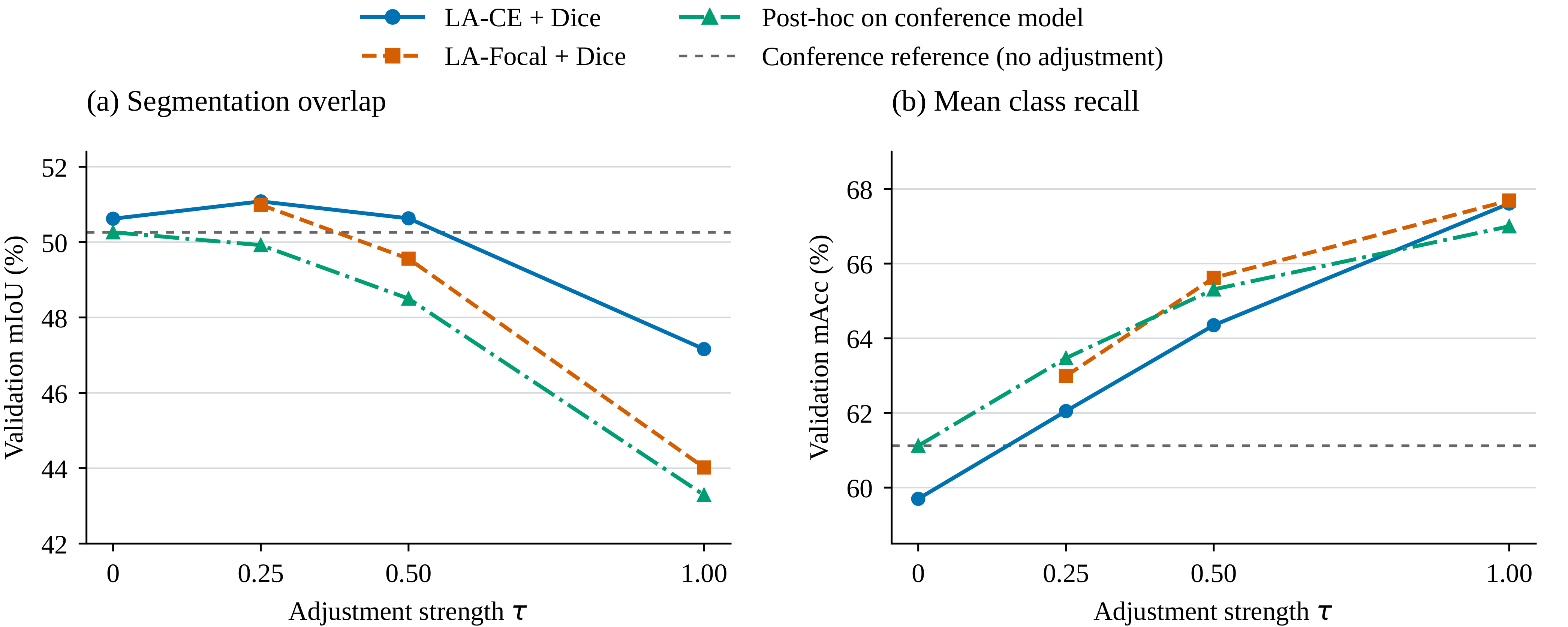}
\caption{Validation sensitivity to adjustment strength:
(a) mIoU and (b) mAcc. LA-CE and LA-Focal use training-time
adjustment; the post-hoc curve reuses the conference checkpoint \cite{caglayan_igarss2026}
with inference-time correction. The LA-CE point at $\tau=0$
is the unadjusted CE + Dice control, not the conference objective.
Lines connect measured settings; horizontal dashed
lines denote the unadjusted conference reference.}
\label{fig:loss_tau_sensitivity}
\end{figure}

Fig.~\ref{fig:loss_tau_sensitivity} shows that stronger correction is not consistently beneficial. Increasing LA-CE adjustment from $\tau=0.25$ to $1.0$ raises validation mAcc
from 62.05\% to 67.61\%, but reduces mIoU from 51.08\% to 47.16\%. Test tail IoU similarly decreases from 25.38\% to 18.82\%. Higher class recall therefore does not ensure better segmentation overlap; the opposing trends are consistent with a recall--precision trade-off under stronger correction. At $\tau=0.25$, LA-Focal yields slightly higher test tail IoU (25.53\%) and mAcc (62.58\%) than LA-CE, but lower validation mIoU (50.99\% versus 51.08\%). Its advantage on these secondary metrics does not change the validation-based objective selection.

Finally, we test inference-only correction by subtracting $\tau\log\pi_k$ from the conference model's prediction logits, without retraining. Every evaluated positive adjustment lowers validation mIoU relative to no correction. The best nonzero setting, $\tau=0.25$, achieves 49.64\% test mIoU and does not recover the training-time improvement. These results support retaining LA-CE + Dice with $\tau=0.25$ for its highest validation mIoU among the evaluated configurations, while acknowledging the observed class-wise trade-offs. The small difference from LA-Focal remains a single-run observation, not evidence of statistically significant superiority.

\begin{table}[t]
	\centering
	\caption{Loss-function ablation on the common DS0 validation and
		test sets (\%). Configuration selection is based on validation mIoU.}
	\label{tab:loss_ablation}
	\footnotesize
	\setlength{\tabcolsep}{3pt}
	\renewcommand{\arraystretch}{1.2}
	\resizebox{\columnwidth}{!}{%
	\begin{tabular}{@{}llc
			S[table-format=2.2]
			S[table-format=2.2]
			S[table-format=2.2]
			S[table-format=2.2]@{}}
		\toprule
		Training objective & Adjustment stage & $\tau$
		& \multicolumn{1}{c}{Validation} & \multicolumn{3}{c}{Test} \\
		\cmidrule(lr){4-4}\cmidrule(lr){5-7}
		& & & \multicolumn{1}{c}{mIoU} & \multicolumn{1}{c}{mIoU} & \multicolumn{1}{c}{mAcc} & \multicolumn{1}{c}{Tail IoU} \\
		\midrule
		Focal + Dice \cite{caglayan_igarss2026} & None & -- & 50.26 & 49.93 & 60.68 & 24.31 \\
		\midrule
		CE + Dice (control) & Training & 0.00 & 50.62 & 50.23 & 59.28 & 24.72 \\
		\textbf{LA-CE + Dice (adopted)} & Training & 0.25 & \textbf{51.08} & \textbf{50.74} & 61.65 & 25.38 \\
		LA-CE + Dice & Training & 0.50 & 50.63 & 50.29 & 63.85 & 24.48 \\
		LA-CE + Dice & Training & 1.00 & 47.16 & 46.94 & 67.25 & 18.82 \\
		\midrule
		LA-Focal + Dice & Training & 0.25 & 50.99 & 50.66 & 62.58 & \textbf{25.53} \\
		LA-Focal + Dice & Training & 0.50 & 49.56 & 49.29 & 65.23 & 23.71 \\
		LA-Focal + Dice & Training & 1.00 & 44.02 & 43.83 & \textbf{67.36} & 17.04 \\
		\midrule
		Focal + Dice (frozen) & Inference & 0.25 & 49.92 & 49.64 & 63.07 & 24.20 \\
		\bottomrule
	\end{tabular}
	}
	
	\parbox{\columnwidth}{\footnotesize
		\vspace{3pt}
		Our conference objective \cite{caglayan_igarss2026} uses $\alpha$-scaled class-weighted Focal + Dice. CE + Dice is the LA-CE implementation with $\tau=0$, without focal modulation or class weights. For training-time LA, Dice and inference use unadjusted logits; LA-Focal also omits explicit focal class weights. The final row reuses the frozen conference checkpoint and applies correction only to prediction logits. For this post-hoc adjustment, $\tau=0.25$ provides the best result among the tested nonzero values, but does not improve upon the original model without adjustment ($\tau=0$). Tail IoU is the mean over Bare, Solar Panel, and Greenhouse. Bold denotes the highest value in each metric column.}
\end{table}

\subsection{Long-Tail Diagnostic Analysis}
\label{subsec:long_tail_diagnostics}

The comparisons in Sec.~\ref{subsec:comparative_eval} and \ref{sec:ablations} establish the effects of sampling, feature selection, and the training objective, but do not characterize the remaining errors. We therefore examine the adopted LA-CE + Dice model ($\tau=0.25$) on the 22,291 DS0 validation patches. The analysis focuses on the three tail classes and the medium-frequency Wetland class, which also has poor segmentation performance.

\begin{figure*}[t]
\centering
\includegraphics[width=\textwidth]{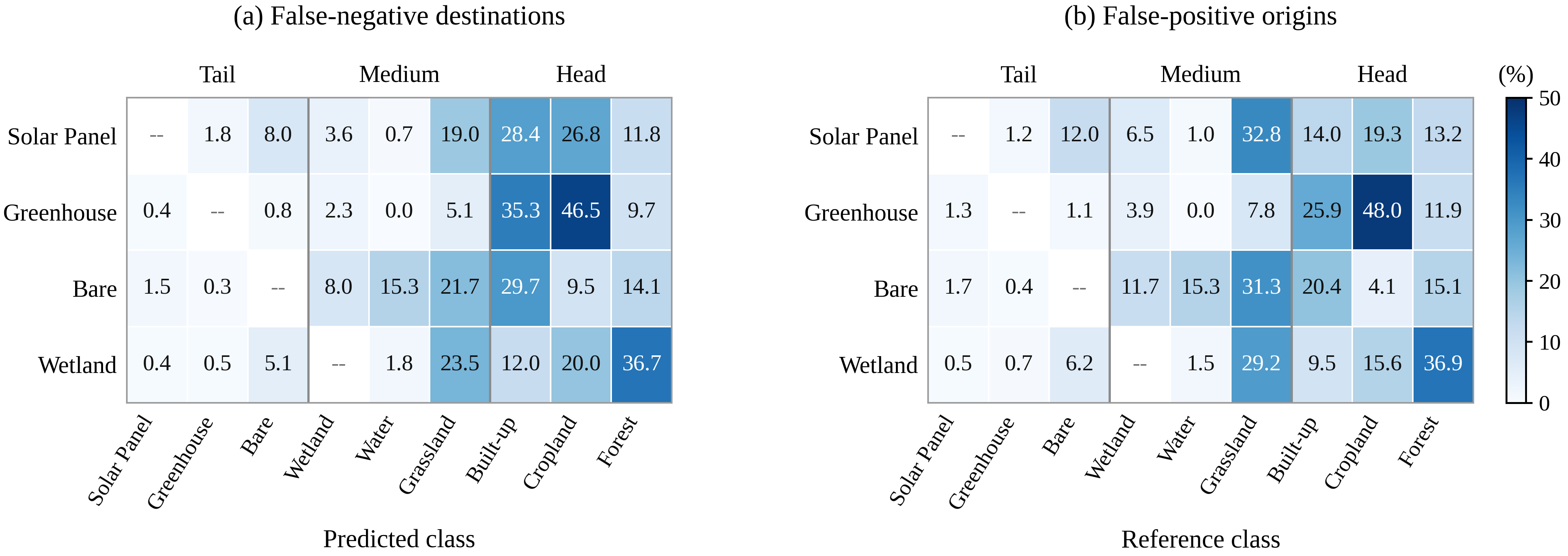}
\caption{Class-specific error composition for our final model on validation set. Each row denotes a diagnosed class. (a) Predicted destinations among its false-negative pixels. (b) Reference-class origins among its false-positive predictions. Each row is normalized independently by that class's false-negative or false-positive count, respectively, and sums to 100\% before rounding; correct-class cells are excluded. Columns follow the fixed Tail--Medium--Head grouping. The first three rows are tail classes; Wetland belongs to the medium group.}
\label{fig:diagnostic_confusion}
\end{figure*}

Fig.~\ref{fig:diagnostic_confusion} separates the destinations of false-negative pixels from the origins of false-positive predictions. These two directions reveal whether errors concentrate around the same competing categories. Greenhouse provides a clear example: Cropland and Built-up jointly account for 81.8\% of its false negatives and 73.9\% of its false positives. The model therefore both assigns Greenhouse pixels to these categories and assigns pixels from these categories to Greenhouse. Wetland and Forest also exhibit confusion in both directions, with Forest accounting for 36.7\% of Wetland misses and 36.9\% of false Wetland predictions. Other classes have different leading error partners: missed Bare pixels are most often assigned to Built-up (29.7\%), whereas Grassland is the largest source of false Bare predictions (31.3\%). Solar Panel similarly has Built-up and Cropland as its leading false-negative destinations, but Grassland as its main false-positive origin. These patterns show which land-cover categories remain difficult to distinguish. Similar HH backscatter responses or spatial context may contribute to these confusions.

\begin{figure*}[t]
\centering
\includegraphics[width=\textwidth]{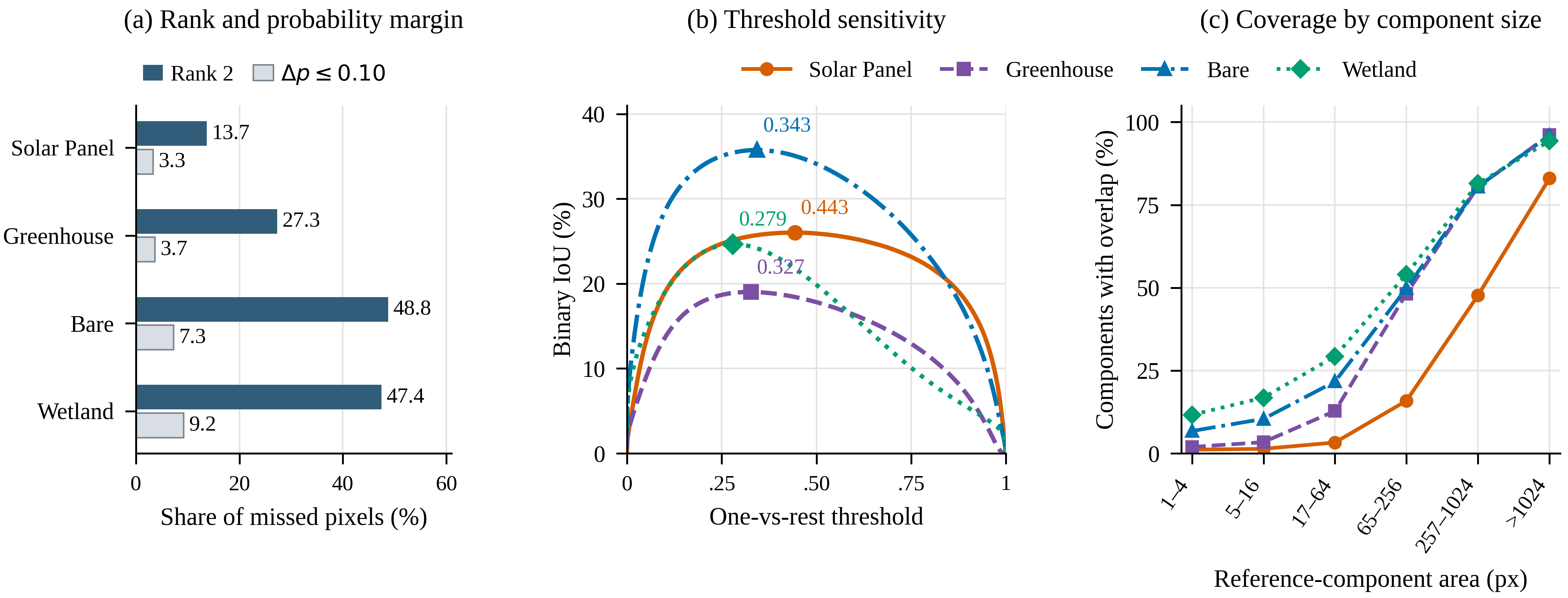}
\caption{Prediction and spatial diagnostics for our model on validation set. (a) Separately computed percentages of each class's missed pixels
	with reference-class rank two or probability margin $\Delta p\leq0.10$, where $\Delta p$ is the winning-minus-reference probability. (b) One-vs-rest IoU sweeps at 0.001 threshold intervals. Markers and annotations identify the maximizing thresholds. Independent binary masks are not a complete multiclass prediction rule. (c) Percentage of patch-level 8-connected reference components with any same-class predicted overlap, grouped by area. Areas above 1024 pixels are pooled using component counts. All panels exclude ignored pixels; the class legend applies to (b) and (c).}
\label{fig:diagnostic_behavior}
\end{figure*}

The missed-pixel analysis in Fig.~\ref{fig:diagnostic_behavior}(a) further distinguishes ranking from decision proximity. The reference class ranks second for 48.8\% of Bare misses and 47.4\% of Wetland misses. However, only 7.3\% and 9.2\%, respectively, have a probability margin $\Delta p_u=\max_j p_{u,j}-p_{u,y_u}$ (winning-minus-reference probability margin) no greater than 0.10. Thus, a second-ranked class is often still well below the winner, and a small decision adjustment cannot be assumed to recover these pixels. Solar Panel shows a different behavior: only 13.7\% of its misses rank second, and the median reference-class probability across all its misses is approximately 0.014. Many Solar Panel errors therefore involve low correct-class scores, rather than a narrowly losing alternative. 

Independent one-vs-rest threshold sweeps provide a complementary assessment of decision sensitivity (Fig.~\ref{fig:diagnostic_behavior}(b)). Although the maximizing thresholds differ, from 0.279 for Wetland to 0.443 for Solar Panel, the largest validation binary-IoU gains are 1.17, 0.64, 1.69, and 0.54 percentage points for Bare, Solar Panel, Wetland, and Greenhouse, respectively. For Solar Panel, its best threshold raises precision from 44.41\% to 51.06\% while reducing recall from 37.18\% to 34.66\%; the improvement therefore reflects a precision--recall trade-off rather than increased recall. The modest gains provide limited support for threshold selection alone to solve the remaining errors. These maxima are selected on validation data, and the independently thresholded masks can overlap; they do not constitute a complete nine-class segmentation rule or establish test-set improvements.

Finally, the spatial analysis reveals a further association with reference-region size (Fig.~\ref{fig:diagnostic_behavior}(c)). Using patch-level 8-connected components, we count a reference component as covered when at least one predicted pixel of the same class overlaps it. This measures any-hit coverage rather than recovered area or boundary accuracy, and larger components provide more opportunities for such an overlap. Coverage increases strongly with reference-component area: Solar Panel coverage rises from 1.1\% for components of 1--4 pixels to 83.0\% for the pooled group above 1024 pixels; the corresponding Greenhouse values are 1.9\% and 96.1\%. Small-region coverage is therefore a substantial weakness, particularly because components of at most 64 pixels constitute 82.9--92.4\% of reference-component counts across the four classes.  This exposes poor coverage of small annotated regions that aggregate pixel IoU alone does not convey. Component statistics weight regions equally rather than by their area, and patch boundaries can split continuous land-cover regions; these components should therefore not be interpreted as counts of physical objects. Together, our diagnostic analyses characterize class-specific confusion, prediction scores, and spatial coverage beyond the preceding ablations. 

\subsection{Qualitative Analysis}
\label{subsec:qualitative_analysis}

\begin{figure*}[t]
\centering
\includegraphics[width=\textwidth]{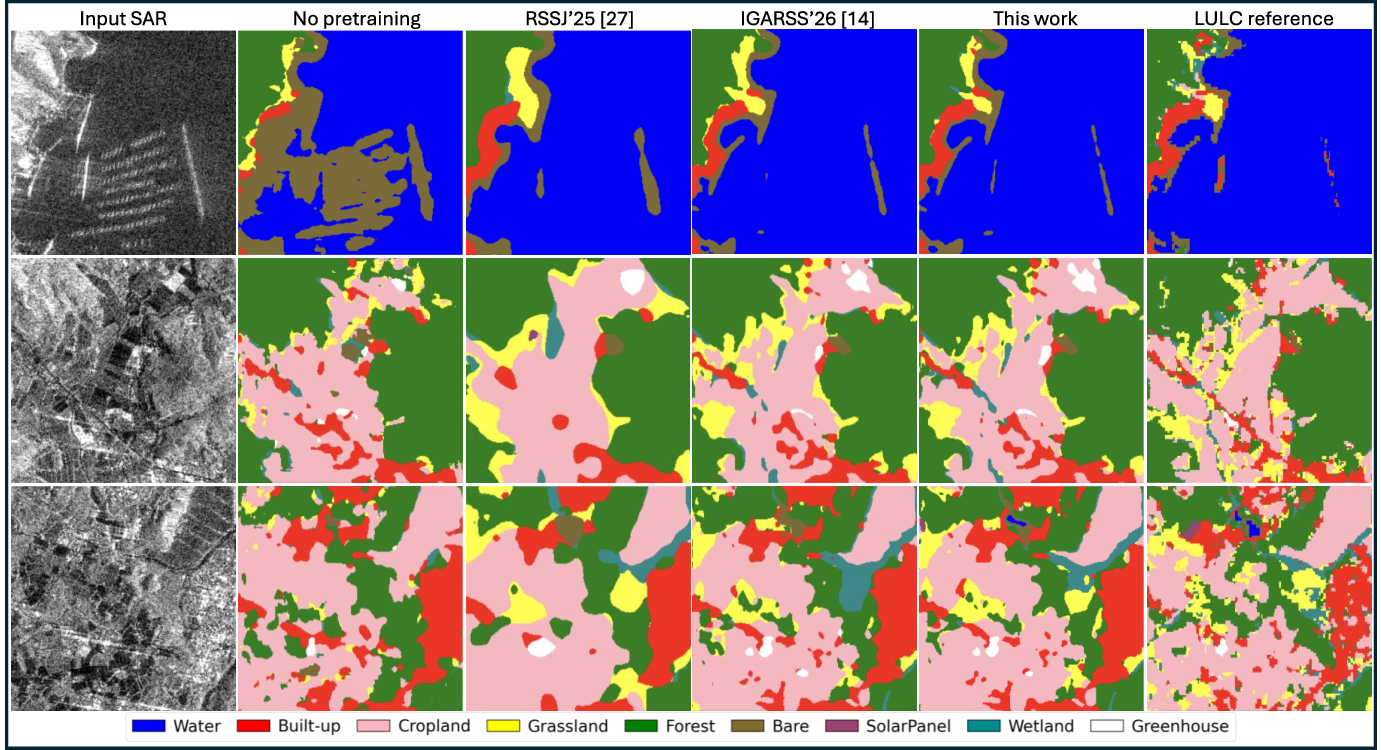}
\caption{Qualitative comparison on three representative $256\times256$ patches. Columns show, from left to right, the HH SAR input, No Pretraining, RSSJ'25~\cite{imamoglu_rssj2025}, IGARSS'26~\cite{caglayan_igarss2026}, This work, and the LULC reference. The examples illustrate differences in spatial delineation, elongated land-cover patterns, and remaining class-specific disagreements.}
\label{fig:qualitative_comparison}
\end{figure*}

Fig.~\ref{fig:qualitative_comparison} compares the reference configurations on three representative $256\times256$ HH patches. The first example primarily demonstrates reduced overprediction of Bare over reference Water. Without pretraining, broad connected Bare regions occupy much of the water area; the pretrained models suppress many of these predictions and better delineate the shoreline. The second and third examples show more localized improvements in elongated Wetland patterns. In the second row, the final prediction extends the diagonal Wetland feature farther toward the center than IGARSS'26 \cite{caglayan_igarss2026}, although gaps remain relative to the reference. In the third row, both our preliminary IGARSS'26 \cite{caglayan_igarss2026} and the refined model in this work retain a Wetland corridor that is largely absent without pretraining, but its width and adjoining class boundaries remain imperfect. Improvements are therefore not uniformly progressive across all methods or regions. Fine mixtures of Cropland, Grassland, and Forest remain simplified, and the reference Solar Panel region near the upper-left Built-up area in the third example is not recovered at its annotated location. These omissions complement the poor small-region coverage identified in Section~\ref{subsec:long_tail_diagnostics}, without establishing a common cause for the errors. 

In the second example, several methods predict Greenhouse in the upper-right region, whereas the reference map labels it as Cropland. A locally bright structure is visible in the SAR observation, but its brightness does not establish the semantic category. This example is therefore treated as a prediction–reference disagreement requiring independent verification. Although the single-polarization SAR observation cannot establish the actual land-cover category, this example highlights the additional challenges introduced by possible reference-label uncertainties when evaluating SAR semantic segmentation.

\begin{figure*}[t]
\centering
\includegraphics[width=0.95\textwidth]{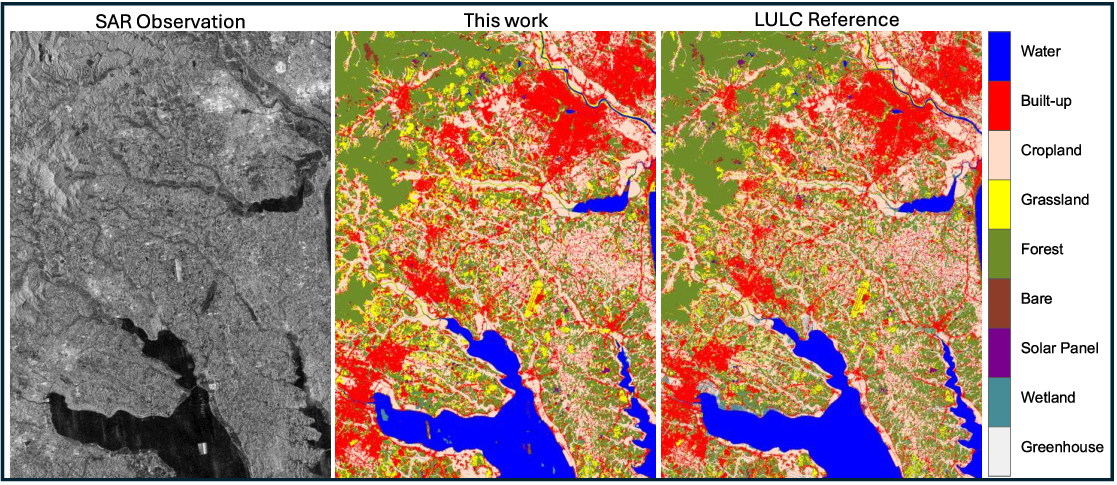}
\caption{Large-area semantic segmentation. From left to right: ALOS-2/PALSAR-2 HH observation, final-model prediction, and LULC reference. The broader footprint illustrates land-cover organization and water-feature continuity beyond the individual patch comparisons.}
\label{fig:qualitative_large_area}
\end{figure*}

Fig.~\ref{fig:qualitative_large_area} provides a complementary view over a larger observation area. The predicted segmentation closely follows the overall land-cover distribution in the reference map, successfully capturing the major water bodies, the narrow winding Water features, extensive Forest regions, and the principal Built-up concentrations and intervening Cropland patterns. This wider view shows the continuity and relative arrangement of land-cover regions beyond individual patches. Nevertheless, some local discrepancies remain. Interestingly, several non-Water predictions within the largest water body correspond to regions exhibiting distinct backscatter variations in the SAR observation. Such differences may reflect local surface conditions, scattering effects, or inconsistencies in the reference annotations rather than solely classification errors. Similarly, the Wetland regions along the water boundaries are not fully recovered, while some Built-up areas appear more spatially consolidated than in the reference. Thus, broad spatial agreement coexists with local classification and boundary errors. The large-area results illustrate the ability of the proposed framework to capture broader land-cover patterns while highlighting the remaining challenges of fine-scale discrimination using single-polarization SAR observations.

\section{Discussion}
\label{sec:discussion}

Our findings highlight the importance of addressing long-tailed SAR semantic segmentation through both data selection and model optimization. Category-aware sampling improves the representation of less frequent land-cover categories and provides clear benefits over uniform random sampling, even when the loss weights remain unchanged. This suggests that increasing the availability of relevant training examples can be more effective than relying on class weighting alone. Nevertheless, the resulting dataset remains imbalanced because each selected patch contains multiple semantic categories, and several original categories are merged into Forest. Our architectural experiments provide another useful insight. The evaluated combinations of the two deepest encoder representations do not improve segmentation over the original configuration, suggesting that additional feature-fusion complexity is not necessarily beneficial when multiscale information is already available to the decoder. Together, these results emphasize the value of improving how the available SAR observations are selected and learned from, rather than introducing architectural complexity without a demonstrated advantage.

The loss-function experiments further illustrate the challenges of learning from an imbalanced semantic distribution. By introducing logit adjustment during training, we improve segmentation performance beyond the unadjusted CE + Dice objective, demonstrating the benefit of incorporating class-frequency information into optimization. However, this benefit depends strongly on the adjustment strength. Increasing the correction improves mean class accuracy but eventually reduces mIoU, revealing a trade-off between recovering pixels from underrepresented categories and introducing additional false-positive predictions. The effects also vary across classes, indicating that greater emphasis on rare categories does not necessarily improve their segmentation quality uniformly. Moreover, applying prior correction only during inference does not reproduce the improvement achieved through training-time adjustment. These findings support our choice of mild logit adjustment while highlighting the importance of balancing class recognition with spatial overlap.

Despite these improvements, our diagnostic analysis reveals persistent and distinct difficulties among the less accurately segmented categories. Greenhouse is frequently confused with Cropland and Built-up, while Wetland and Bare exhibit different confusion patterns involving surrounding land-cover categories. Solar Panel presents a particularly challenging case, as many missed pixels receive low probabilities for their reference class rather than narrowly losing to another prediction. We also observe that smaller annotated regions are substantially less likely to be recovered, even when larger regions of the same category are recognized. These findings suggest that the remaining errors cannot be explained by class frequency alone. The characteristics of single-polarization HH L-band observations may also contribute to these difficulties. Limited polarization diversity, finite spatial resolution, speckle, and geometry-dependent scattering can reduce the distinction between certain land-cover types, particularly small installations such as Solar Panels and Greenhouses. Combined with limited training examples, these observational constraints may make reliable discrimination especially challenging.

The qualitative results provide a complementary perspective on these limitations. Our framework captures the general organization of land cover across larger observation areas, including major water bodies, forest regions, and built-up patterns, while localized structures and some class boundaries remain difficult to reproduce accurately. Interpreting these discrepancies also requires consideration of the reference data. The HR-LULC maps represent land-cover information over 2022 and may not correspond exactly to conditions at each SAR acquisition date. Seasonal changes, temporary agricultural structures, spatial misalignment, and annotation uncertainties can therefore introduce differences between the observed scattering patterns and their assigned semantic labels. This is particularly relevant to Greenhouse, Cropland, and other categories whose spatial extent or physical characteristics may change over time. Such uncertainty does not necessarily explain an individual prediction error, but it highlights the importance of temporally consistent and spatially accurate reference information when evaluating fine-scale SAR segmentation.

Overall, our study demonstrates that category-aware supervision and appropriately controlled prior-aware optimization can improve long-tailed segmentation while retaining the established hierarchical SAR architecture. At the same time, the remaining class-specific confusion and poor recovery of small regions indicate that improving aggregate segmentation accuracy is only part of the challenge. Future investigations could explore additional polarization information and multitemporal SAR observations to better distinguish categories with overlapping scattering characteristics. More accurate and temporally matched reference data, together with learning strategies that better preserve small and uncommon structures, are also promising directions. Evaluating these developments through both class-wise segmentation metrics and small-region recognition would provide a more complete understanding of their practical value for large-area SAR land-cover mapping.

\section{Conclusion}
\label{sec:conclusion}
In this work, we present a framework for nine-class land-cover segmentation of single-polarization ALOS-2/PALSAR-2 HH imagery to investigate long-tailed learning. Our framework incorporates high-resolution encoder features with a progressive upsampling head to preserve spatial details. On the Japan-wide benchmark, combining mildly logit-adjusted cross-entropy with Dice loss improved test IoU across all nine classes over the  baseline model consistently. The ablations showed that category-aware patch selection produced the largest gains for rare classes without increasing the number of training patches. At the coarsest decoder scale, features from the final encoder stage alone achieved the best results among the configurations tested. The diagnostic analysis further revealed where rare-category mapping remains difficult. Greenhouse pixels were frequently confused with Cropland or Built-up, while the smallest annotated Solar Panel regions were poorly detected. The modest gains from threshold adjustment suggest that improving class discrimination and preserving fine spatial details remain important for recovering these regions. Evaluating region coverage alongside class-wise IoU can further help determine whether improvements in pixel-level recognition translate into more complete land-cover maps.

\section*{Acknowledgments}
This work is supported by AIST policy-based budget project ``R\&D on Generative AI Foundation Models for the Physical Domain". This work is also supported by Japan Science and Technology Agency (JST) as part of Adopting Sustainable Partnerships for Innovative Research Ecosystem (ASPIRE), Grant Number JPMJAP2518. We used ABCI 3.0 provided by AIST and AIST Solutions with support from ``ABCI 3.0 Development Acceleration Use". The ALOS-2 original data are copy-righted by JAXA and provided under the JAXA-AIST agreement.

\bibliographystyle{IEEEtran}
\bibliography{egbib}

 





\end{document}